\documentclass{article} 
\usepackage{iclr2027_conference,times}
\usepackage{algorithm}
\usepackage{algpseudocode}
\usepackage{amssymb}
\usepackage{booktabs}

\usepackage{amsmath,amsfonts,bm}

\newcommand{\nmv}{\scriptscriptstyle \mathrm{NMV}}
\newcommand{\nme}{\scriptscriptstyle \mathrm{NME}}
\newcommand{\bnd}{\scriptscriptstyle \mathrm{BND}}

\newcommand{\tft}{\textbf{TopoFT}}

\def\eqref#1{equation~\ref{#1}}

\def\1{\bm{1}}

\DeclareMathAlphabet{\mathsfit}{\encodingdefault}{\sfdefault}{m}{sl}
\SetMathAlphabet{\mathsfit}{bold}{\encodingdefault}{\sfdefault}{bx}{n}

\def\gE{{\mathcal{E}}}
\def\gF{{\mathcal{F}}}

\def\gM{{\mathcal{M}}}

\def\gS{{\mathcal{S}}}

\def\gV{{\mathcal{V}}}

\usepackage{amsthm}

\usepackage{hyperref}
\usepackage{url}
\usepackage{multirow}
\usepackage{graphicx}
\usepackage{float}
\usepackage{wrapfig}

\usepackage{xcolor} 

\newtheorem{proposition}{Proposition}

\title{Taming TRELLIS.2: Topology-Aware Online Post-Training for 3D Mesh Generation
}

\author{Zheng Xia, Manyi Li, Zichen Zhong, Yongshun Gong, Haoliang Sun\thanks{Corresponding author: Haoliang Sun (\href{mailto:haolsun@sdu.edu.cn}{\texttt{haolsun@sdu.edu.cn}}).}\\
School of Software, Shandong University, Jinan, China}

\iclrfinalcopy

\hypersetup{pdftitle={Taming TRELLIS.2: Topology-Aware Online Post-Training for 3D Mesh Generation},
pdfauthor={Zheng Xia, Manyi Li, Zichen Zhong, Yongshun Gong, Haoliang Sun}}
\begin{document}

\maketitle

\begin{abstract}
Directly generating 3D assets is essential for scalable 3D content creation. 
Recent latent flow-based 3D generative models, such as TRELLIS.2, achieve impressive generation quality and efficiency by employing expressive 3D representations that support arbitrary topology. 
This flexibility can introduce non-manifold structures when regular topology is desired.
We propose \textit{TopoFT}, a topology-aware fine-tuning method for online post-training of pretrained 3D generators that improves topological regularity without modifying the underlying O-Voxel representation or restricting its support for arbitrary topology.
Our diagnostic analysis identifies Stage-2 shape-SLat generation as a major source of topology irregularity. Since topology is evaluated globally while individual irregularities are spatially localized, TopoFT decomposes each mesh-level group-relative advantage into additive token attributions that sum to the mesh-level advantage. An anchored dual-branch objective then reinforces favorable local trajectories while stably suppressing unfavorable ones.
Across four unseen benchmarks, TopoFT consistently reduces non-manifold edges, non-manifold vertices, and boundary edges without systematic degradation in geometric fidelity.
These improvements translate into substantial downstream benefits: the target-reaching rate under aggressive QEM simplification increases from 52.7--91.0\% to 95.8--99.4\%, while the open-wall ratio in downstream slicing decreases from 15.7--22.9\% to 8.0--14.5\%.
Project page: \url{https://xiazheng-wdf.github.io/TopoFT/}.
\end{abstract}

\section{Introduction}
\begin{figure}[t]
    \centering
    \includegraphics[width=\linewidth]{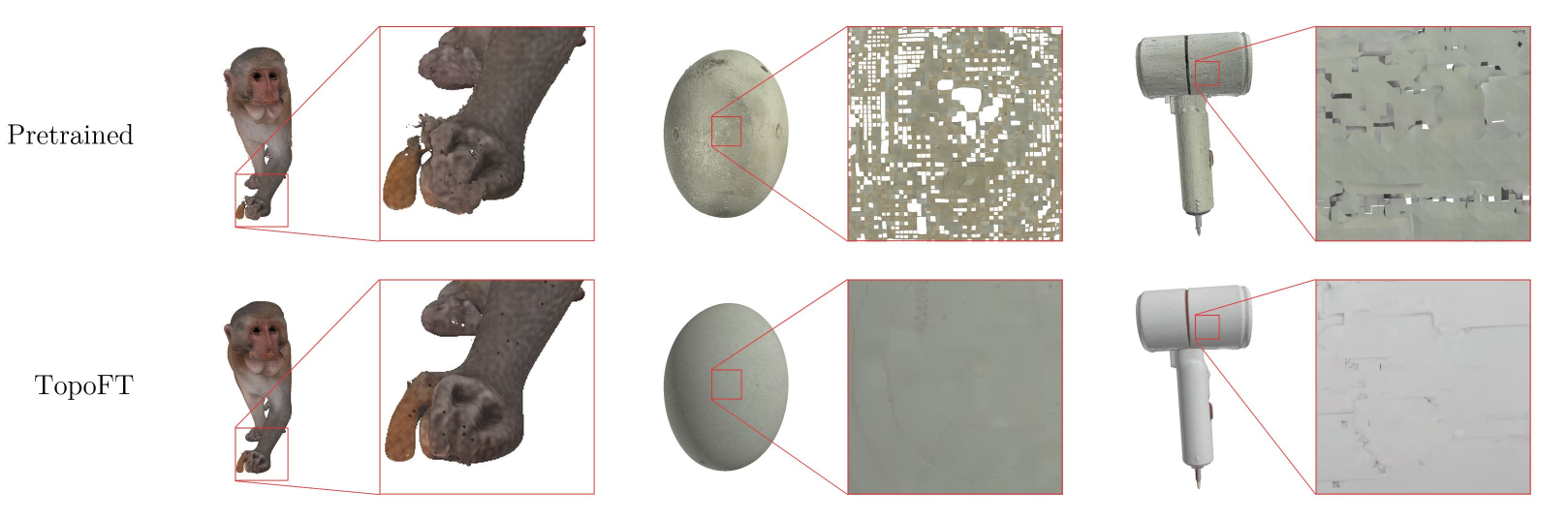}
    \caption{
    Qualitative comparison between pretrained TRELLIS.2 and TopoFT.
    Red boxes mark local topology irregularities, and zoomed-in views show their reduction with TopoFT.
    \textbf{See Supplementary Material for a rotating comparison video.}
    }
    \label{fig:topology-teaser}
\end{figure}

Recent latent flow-based 3D models have achieved remarkable progress in high-quality image-to-3D generation. 
Rather than directly predicting explicit meshes, these methods generate expressive latent geometric representations that are subsequently decoded into meshes~\citep{trellis2025,zhao2025hunyuan3d}. 
While such representations provide strong geometric flexibility, the resulting meshes may contain topology irregularities, including non-manifold edges, non-manifold vertices, and boundary edges~\citep{botsch2010polygonmesh}. 
As shown in Fig.~\ref{fig:topology-teaser}, these irregularities can be visually subtle but substantially affect downstream applications that require regular, manifold, or watertight geometry ~\citep{zheng2024visualpreserving,wei2025neumanifold}.   

A common solution is to repair generated meshes through post-processing ~\citep{wen2025feature,manifoldplus2020}. 
However, post-processing corrects individual outputs without improving the underlying generator. Topology-aware fine-tuning offers a more fundamental alternative, but is challenging for latent flow-based generators: \textit{topology is evaluated only after mesh decoding, whereas optimization is performed over latent representations}. 
Moreover, \textit{mesh-level topology feedback is global, while individual irregularities are spatially localized}. Uniformly assigning the same feedback to all latent tokens therefore provides an imprecise optimization signal.

In this work, we propose \textit{TopoFT}, a topology-aware fine-tuning method
for online post-training of TRELLIS.2.
A controlled diagnostic study identifies Stage-2 shape-SLat generation as a
major source of topology irregularity, motivating us to directly fine-tune
the Stage-2 flow model while leaving the underlying representation
and decoding pipeline unchanged.
To bridge the mismatch between global topology evaluation and local latent
optimization, TopoFT decomposes the mesh-level group-relative advantage into
token attributions.
Directly applying negative token attributions to a squared flow-matching loss
is ill-posed, as the objective becomes unbounded below.
We therefore introduce an anchored dual-branch objective that reinforces favorable tokens toward their flow-matching targets while assigning unfavorable tokens finite anchor-relative targets for stable optimization.

Across four unseen benchmarks, TopoFT consistently improves topological regularity without systematic degradation in geometric fidelity.
More importantly, these improvements translate into substantially better downstream processability, enabling more reliable mesh simplification and markedly reducing open-wall artifacts in slicing.

Our main contributions are summarized as follows: 
\begin{itemize} 
\item We systematically diagnose topology irregularities in the TRELLIS.2 generation pipeline and identify Stage-2 shape-SLat generation as a major source.  
\item We propose TopoFT, which transfers global mesh-level topology feedback to spatial shape-SLat tokens and introduces an anchored dual-branch objective for stable signed topology-aware optimization.  
\item Extensive experiments show substantial improvements in mesh topology while preserving geometric fidelity, together with clear gains in downstream mesh simplification and slicing. 
\end{itemize} 

\section{Related Work}

\textbf{3D Mesh Generation.}
Flow-based models have been applied to various 3D data generation tasks, including medical volume synthesis~\citep{sun2019dualglow} and grasp pose generation~\citep{zhong2026riemannianmeanflow}.
Mesh generation requires modeling both geometry and connectivity.
Recent mesh generators represent geometry through discrete tokens, autoregressive sequences, or continuous latent representations~\citep{scalingmesh2025,meshanythingv2,treemeshgpt2025,meshripple2026,meshflow2026}.
TRELLIS and TRELLIS.2 generate structured 3D latents that are subsequently decoded into meshes~\citep{trellis2025,trellis2}.
Recent methods have also incorporated topology-aware structures or connectivity constraints into mesh generation and reconstruction.
LATO and LATO.2 model topology through structured latent representations and connectivity generation~\citep{zhao2026lato,long2026lato2}, while TopoMesh and ExMesh address topology during mesh autoencoding and reconstruction~\citep{topomesh2026,exmesh2026}.
A separate line of work repairs non-manifold geometry or reconstructs manifold surfaces from imperfect meshes~\citep{hetroy2011meshrepair,manifoldplus2020}.
Unlike these approaches, TopoFT does not redesign the representation, decoder, or mesh extraction procedure, but instead improves an existing generator through topology-aware post-training.

\textbf{Generative Post-Training.}
Reward- and preference-based post-training has been widely studied for diffusion and flow models~\citep{ddpo2024,diffusiondpo2024,gdro2026}. In 3D generation, DSO uses object-level simulation feedback to align pretrained generators~\citep{dso2025}.
A key challenge is credit assignment: sample-level rewards do not reveal which parts of the representation contribute to the measured quality.
Recent work explores finer-grained credit assignment during generation~\citep{tempflowgrpo2026}.
TopoFT instead derives token attributions directly from decoded mesh-topology statistics, without semantic annotations or an auxiliary learned reward model.

\section{Preliminaries and Diagnostic Analysis}
\label{sec:preliminaries}

\subsection{TRELLIS.2 and Mesh Topology}

\textbf{TRELLIS.2 geometry generation.}
TRELLIS.2 generates geometry through three stages: Stage-1 predicts a sparse
structure, Stage-2 generates shape-SLat tokens over its active
locations using a conditional flow model, and Stage-3 uses the pretrained Sparse Compression VAE (SC-VAE) decoder to map
shape-SLat tokens to O-Voxel, from which the final mesh $\gM=(\gV,\gE,\gF)$ is extracted, where $\gV$, $\gE$, and $\gF$ denote the sets of vertices, edges, and faces.
Given an image condition $c$, let $\gS=\{\mathbf{s}_j\}_{j=1}^{N}$ denote the active spatial locations produced by Stage-1 and $x_0=\{x_{0,j}\}_{j=1}^{N}$ the corresponding shape-SLat tokens generated by Stage-2.
Here, $N$ denotes the number of active shape-SLat tokens.
The Stage-2 flow model, parameterized by $\theta$, predicts a velocity for each token,
\begin{equation}
v_{\theta}(x_t,t,c,\gS)
=
\{v_{\theta,j}(x_t,t,c,\gS)\}_{j=1}^{N},
\end{equation}
where $t\in[0,1]$ denotes the flow time, $x_t$ denotes the noisy shape-SLat sample at time $t$, and $v_{\theta,j}$ denotes the predicted velocity of token $j$.
These velocities are integrated from Gaussian noise to obtain $x_0$.

\textbf{Mesh topology statistics.} Following standard polygon-mesh definitions~\citep{botsch2010polygonmesh}, we consider non-manifold edges (NME), non-manifold vertices (NMV), and boundary edges (BND). An NME is incident to more than two faces, an NMV has incident faces that do not form a single continuous local surface, and a BND is incident to exactly one face. Denoting their corresponding sets by $\gE_{\nme}$, $\gV_{\nmv}$, and $\gE_{\bnd}$, we quantify the prevalence of these topology irregularities within each mesh using the normalized ratios 
\begin{equation} 
\rho_{\nme} = |\gE_{\nme}| \,/\, |\gE|, \qquad \rho_{\nmv} = |\gV_{\nmv}|\,/\,|\gV|, \qquad \rho_{\bnd} = |\gE_{\bnd}|\,/\,|\gE|. 
\end{equation} 
Here, $|\cdot|$ denotes the cardinality of a set.
Degenerate meshes with $|\gV|=0$ or $|\gE|=0$ are handled separately (App.~\ref{app:degenerate_meshes}).
These configurations are not inherently invalid: open or non-manifold structures may be necessary for representing arbitrary topology. We treat them as topology irregularities only when regular surface topology is desired.

\subsection{Diagnosing the Sources of Topology Irregularity}
\label{sec:topology_diagnosis}

\begin{figure}[t]
    \centering
    \includegraphics[width=\textwidth]{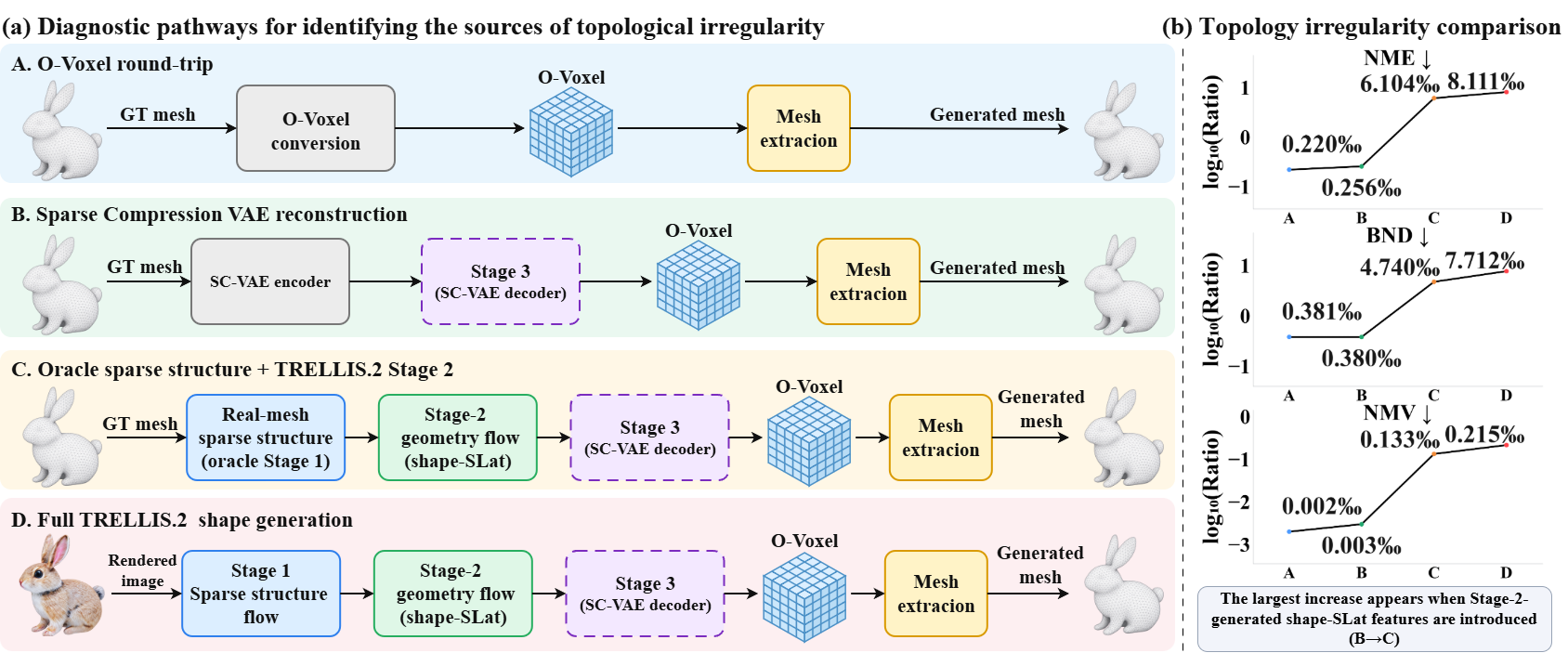}
\caption{ \textbf{Diagnosing topology irregularity in TRELLIS.2.} (a) Four controlled pipelines progressively isolate the contributions of O-Voxel meshing, SC-VAE reconstruction, Stage-2 shape-SLat generation, and full TRELLIS.2 generation on 5,000 topology-regular meshes. (b) NME, NMV, and BND ratios on logarithmic scales; annotations report the original values in per mille (\textperthousand). Introducing Stage-2-generated shape-SLat tokens causes the largest increase in topology irregularity, while Stage-1 introduces additional irregularity. }
    \label{fig:topology_diagnosis}
\end{figure}

Topology irregularity may be introduced at different stages of the TRELLIS.2 generation pipeline. To localize its primary source, we conduct a controlled study on 5,000 topology-regular meshes from the Fusion 360 Gallery Segmentation Dataset~\citep{lambourne2021brepnet}. As illustrated in Fig.~\ref{fig:topology_diagnosis}, we progressively introduce O-Voxel meshing, SC-VAE reconstruction, Stage-2 generation, and full TRELLIS.2 generation while measuring the resulting topology irregularity. Further implementation details of the diagnostic pipelines are provided in App.~\ref{app:topology_diagnosis}.  

The dominant increase occurs when Stage-2-generated shape-SLat tokens are introduced: from pipeline B to C, the NME, NMV, and BND ratios increase by approximately $23.8\times$, $44.3\times$, and $12.5\times$. Stage-1 introduces an additional increase, whereas O-Voxel round-trip meshing and SC-VAE reconstruction contribute comparatively little. These results identify Stage-2 shape-SLat generation as a major source of topology irregularity and motivate us to post-train the Stage-2 flow model while keeping Stage-1 and Stage-3 fixed. The spatial organization of shape-SLat tokens further provides a natural interface for localizing mesh-level topology feedback.
\section{Method}

For each image, we generate several meshes with a shared Stage-1 sparse structure and use differences in local connectivity
to guide the flow update at each shape-SLat token.

\subsection{Topology-Aware Online Post-Training}
\label{sec:problem_setup}

\textbf{Topology irregularity cost.}
Let $\mathcal{M}=\mathrm{Dec}(x_0)$ be the mesh obtained by Stage-3 O-Voxel decoding and mesh extraction. We combine the three ratios from Sec.~\ref{sec:preliminaries} into a single cost
\begin{equation}
D_{\mathrm{topo}}(\mathcal{M})
=
w_1 \rho_{\nme}(\mathcal{M})
+
w_2 \rho_{\nmv}(\mathcal{M})
+
w_3 \rho_{\bnd}(\mathcal{M}),
\label{eq:topology_irregularity_cost}
\end{equation}
where $w_1$, $w_2$, and $w_3$ control the relative importance of the three topology statistics.

\textbf{Complexity-preserving regularization.}
Optimizing the irregularity ratios alone admits degenerate solutions. The model can reduce the number of defects by simplifying the geometry without correcting irregular connectivity. In our ablation, mesh complexity progressively collapses (App.~\ref{app:complexity_regularization}).
We therefore cache, for each image $c$, the Stage-1 sparse
structure $\mathcal{S}$ and a non-empty reference mesh
$\mathcal{M}^{\mathrm{ref}}=(\mathcal{V}^{\mathrm{ref}},
\mathcal{E}^{\mathrm{ref}},\mathcal{F}^{\mathrm{ref}})$ generated by the
frozen pretrained Stage-2 flow model under $\mathcal{S}$.
Since vertex, edge, and face counts decline together in this ablation (Fig.~\ref{fig:no_complexity_collapse}), we use the edge count as a proxy for mesh complexity and penalize its relative deviation from the reference edge count.
\begin{equation}
D_{\mathrm{comp}}
\left(
\mathcal{M},
\mathcal{M}^{\mathrm{ref}}
\right)
=
w_4
\frac{
\left|
|\mathcal{E}^{\mathrm{ref}}|
-
|\mathcal{E}|
\right|
}{
|\mathcal{E}^{\mathrm{ref}}|
}.
\label{eq:complexity_regularization}
\end{equation}
The weight $w_4$ controls the strength of this penalty. The full cost is
\begin{equation}
D(x_0)
=
D_{\mathrm{topo}}(\mathcal{M})
+
D_{\mathrm{comp}}(\mathcal{M},\mathcal{M}^{\mathrm{ref}}).
\label{eq:regularized_topology_cost}
\end{equation}

\textbf{Topology-guided online objective.}
Let $\mathcal{C}$ denote the dataset of conditioning images.
Let $p_{\theta}(x_0\mid c,\mathcal{S})$ denote the Stage-2 shape-SLat
distribution conditioned on image $c$ and the Stage-1 sparse structure
$\mathcal{S}$. We seek to minimize the expected regularized topology cost:
\begin{equation}
\min_{\theta}\;
\mathbb{E}_{c\sim\mathcal{C}}
\mathbb{E}_{x_0\sim p_{\theta}(\cdot\mid c,\mathcal{S})}
\left[D(x_0)\right].
\label{eq:topology_objective}
\end{equation}
Since mesh extraction is non-differentiable, we optimize a group-relative flow-matching surrogate for Eq.~\ref{eq:topology_objective}.

At the start of each online round, we freeze a copy $\theta_{\mathrm{old}}$ of the current Stage-2 flow model for sampling. For each image $c$, we retrieve its cached sparse structure $\mathcal{S}$ and draw
$\{x_0^{(i)}\}_{i=1}^{K}\sim p_{\theta_{\mathrm{old}}}(\cdot\mid c,\mathcal{S})$.
The reference mesh remains fixed throughout training.
We decode each sample, compute its cost $D^{(i)}=D(x_0^{(i)})$, and define its mesh-level group-relative advantage,
\begin{equation}
A^{(i)}
=
\frac{\bar D-D^{(i)}}{\sigma_D+\zeta},
\label{eq:group_advantage}
\end{equation}
where $\bar D$ and $\sigma_D$ are the mean and standard deviation of the $K$ group costs, and $\zeta>0$ is a small constant for numerical stability.
Samples with below-average cost receive positive advantages, while those with above-average cost receive negative advantages.

\subsection{Mesh-to-Token Topology Attribution}
\label{sec:token_credit}

The group-relative advantage $A^{(i)}$ evaluates the entire mesh. However, topology irregularities are spatially localized, and the Stage-2 flow model predicts a velocity for each shape-SLat token.
Assigning the same advantage to every token would reinforce even the regions responsible for defects in a mesh with a positive advantage.
We therefore use the shared sparse structure to decompose the mesh-level cost and its group-relative advantage into spatially aligned token contributions.

\textbf{Mesh-to-token cost decomposition.}
Let $\mathbf{p}_u$ be the O-Voxel coordinate of vertex $u$. For shape-SLat and O-Voxel grid resolutions $R$ and $G$, respectively, the mapping
$\pi(\mathbf{p}_u)=\lfloor (R/G)\mathbf{p}_u\rfloor$
assigns $u$ to the active token at $\mathbf{s}_j=\pi(\mathbf{p}_u)$.
For vertex and edge sets $\mathcal{V}'$ and $\mathcal{E}'$, token $j$ receives the counts
\begin{equation}
C_j(\mathcal{V}')
=
\sum_{u\in\mathcal{V}'}
\mathbf{1}\!\left[\pi(\mathbf{p}_u)=\mathbf{s}_j\right],
\quad
C_j(\mathcal{E}')
=
\frac{1}{2}
\sum_{(u,v)\in\mathcal{E}'}
\left(
\mathbf{1}\!\left[\pi(\mathbf{p}_u)=\mathbf{s}_j\right]
+
\mathbf{1}\!\left[\pi(\mathbf{p}_v)=\mathbf{s}_j\right]
\right).
\label{eq:token_count}
\end{equation}
Here, $\mathbf{1}[\cdot]$ denotes the indicator function. An edge contributes one unit to a token if both endpoints map to it. Otherwise, each endpoint token receives half a unit.
By construction,
$\sum_j C_j(\mathcal{V}')=|\mathcal{V}'|$ and
$\sum_j C_j(\mathcal{E}')=|\mathcal{E}'|$.

The complexity penalty depends on the net change in edge count. To allow local increases and decreases to offset one another, we use a common sign in the decomposition of Eq.~\ref{eq:complexity_regularization},
$s^{(i)}=\operatorname{sign}(|\mathcal{E}^{\mathrm{ref}}|-|\mathcal{E}^{(i)}|)$,
with $\operatorname{sign}(0)=0$.
The token cost contribution is then
\begin{equation}
\begin{aligned}
q^{(i)}_{j}
={}&
w_1
\frac{C_j(\mathcal{E}_{\nme}^{(i)})}{|\mathcal{E}^{(i)}|}
+
w_2
\frac{C_j(\mathcal{V}_{\nmv}^{(i)})}{|\mathcal{V}^{(i)}|}
+
w_3
\frac{C_j(\mathcal{E}_{\bnd}^{(i)})}{|\mathcal{E}^{(i)}|}
+
w_4 s^{(i)}
\frac{
C_j(\mathcal{E}^{\mathrm{ref}})
-
C_j(\mathcal{E}^{(i)})
}{
|\mathcal{E}^{\mathrm{ref}}|
}.
\end{aligned}
\label{eq:token_cost_contribution}
\end{equation}

Each $q_j^{(i)}$ is an additive contribution to the mesh-level cost. It can be negative when the local change in edge count opposes the overall change. Summing over tokens recovers the three mesh-wide ratios with their original weights. In the last term, $s^{(i)}$ turns the net change in edge count into its absolute value. Hence $\sum_j q_j^{(i)}=D^{(i)}$.
For empty meshes, we distribute the penalty over the reference support (App.~\ref{app:degenerate_meshes}).

\textbf{Global-advantage-preserving token attribution.}
For the $K$ samples generated under the same condition and sparse structure,
let $\bar q_j=\frac{1}{K}\sum_{i=1}^{K}q^{(i)}_{j}$ denote the group-average
contribution at token $j$.
Since $D^{(i)}=\sum_jq^{(i)}_{j}$, we have $\bar D=\sum_j\bar q_j$.
The mesh-level group-relative advantage therefore admits the exact decomposition
\begin{equation}
A^{(i)}
=
\frac{\bar D-D^{(i)}}{\sigma_D+\zeta}
=
\sum_{j=1}^{N}a^{(i)}_{j},
\qquad
a^{(i)}_{j}
=
\frac{\bar q_j-q^{(i)}_{j}}{\sigma_D+\zeta}.
\label{eq:advantage_decomposition}
\end{equation}
The shared denominator $\sigma_D+\zeta$ preserves the relative magnitudes of local cost differences. Normalizing each token by its own standard deviation could give a large attribution to a small cost difference simply because the local variance is low.
A token with $q_j^{(i)}>\bar q_j$ receives a negative attribution even when the mesh-level advantage is positive.

\subsection{Anchored Dual-Branch Flow Optimization}
\label{sec:dual_branch}

The sign of $a_j^{(i)}$ determines whether to reinforce or suppress the sampled trajectory at token $j$. Its magnitude scales the gradient at the sampling model's prediction, which we use as the anchor.

\textbf{Flow-matching target and anchor.}
For each sample $x_0^{(i)}$, we draw a timestep $t^{(i)}$ from the logit-normal distribution in App.~\ref{app:training_configuration} and independent noise $\epsilon^{(i)}\sim\mathcal{N}(0,I)$. The noisy latent and target velocity are
\begin{equation}
x_{t}^{(i)}
=
(1-t^{(i)})x_0^{(i)}+t^{(i)}\epsilon^{(i)},
\qquad
v^{\star,(i)}
=
\epsilon^{(i)}-x_0^{(i)},
\label{eq:flow_matching_pair}
\end{equation}
respectively. We evaluate the trainable Stage-2 flow model and the frozen sampling model at the same noisy latent and timestep. For token $j$, let $v_{\theta,j}^{(i)}$ denote the trainable prediction, $v_j^{\star,(i)}$ the target, and
\begin{equation}
v_{\mathrm{old},j}^{(i)}
=
\operatorname{sg}\!\left[
v_{\theta_{\mathrm{old}},j}^{(i)}
(x_t^{(i)},t^{(i)},c,\mathcal{S})
\right]
\end{equation}
the anchor. The stop-gradient operator $\operatorname{sg}$ keeps the anchor fixed during each update.

\textbf{Positive branch.}
A positive attribution indicates that the token's cost contribution is below its group mean. We therefore reinforce the sampled trajectory at this token. For $a_j^{(i)}\geq 0$, the weighted flow-matching loss is $a_j^{(i)}\|v_{\theta,j}^{(i)}-v_j^{\star,(i)}\|_2^2$.

\begin{wrapfigure}[16]{r}{0.40\textwidth}
    \centering
    \includegraphics[width=\linewidth]{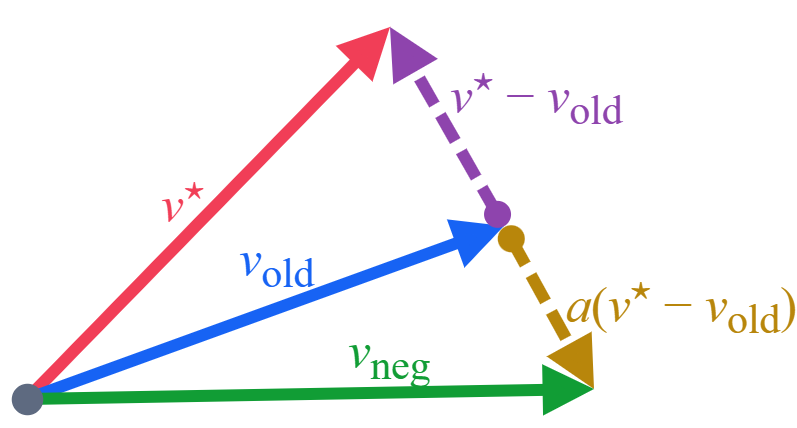}
    \caption{
\textbf{The anchored negative branch.}
The sampling model's prediction $v_{\mathrm{old}}$ serves as a
reference for the geometric behavior we aim to retain.
For negative topology feedback ($a<0$), we view
$v^\star-v_{\mathrm{old}}$ as an unfavorable deviation
from this reference and construct the negative target
in the opposite direction. 
    }
    \label{fig:negative_branch}
\end{wrapfigure}

\textbf{Anchored negative branch.}
For $a_j^{(i)}<0$, the weighted flow-matching loss is unbounded below.
We instead choose a finite target that preserves the gradient of this loss at the anchor.
Omitting the sample and token indices, we equate the gradients of $\|v-u\|_2^2$ and $a\|v-v^\star\|_2^2$ at $v=v_{\mathrm{old}}$, obtaining
$2(v_{\mathrm{old}}-u)=2a(v_{\mathrm{old}}-v^\star)$.
Solving for $u$ gives
\begin{equation}
v_{\mathrm{neg},j}^{(i)}
=
v_{\mathrm{old},j}^{(i)}
+
a^{(i)}_{j}
\left(
v_{j}^{\star,(i)}
-
v_{\mathrm{old},j}^{(i)}
\right),
\qquad a^{(i)}_{j}<0.
\label{eq:negative_target}
\end{equation}
The negative target lies on the opposite side of the anchor from the flow-matching target (Fig.~\ref{fig:negative_branch}).
Since $|a_j^{(i)}|$ already scales this displacement, we use an unweighted squared loss for the negative branch.

\textbf{Unified signed local update.}
Combining both branches, we optimize
\begin{equation}
\ell_{j}^{(i)}
=
\begin{cases}
a^{(i)}_{j}
\left\|
v_{\theta,j}^{(i)}-v_{j}^{\star,(i)}
\right\|_2^2,
& a^{(i)}_{j}\geq0,
\\[2mm]
\left\|
v_{\theta,j}^{(i)}-v_{\mathrm{neg},j}^{(i)}
\right\|_2^2,
& a^{(i)}_{j}<0.
\end{cases}
\label{eq:token_dual_branch}
\end{equation}

\begin{proposition}[Global-to-local and signed-gradient preservation]
\label{prop:topoft_properties}
TopoFT satisfies the following two properties.

\textit{(i) Exact global-to-local preservation.}
The token cost contributions and token attributions in
Eqs.~\ref{eq:token_cost_contribution} and~\ref{eq:advantage_decomposition}
exactly preserve their corresponding global quantities:
\begin{equation}
D^{(i)}
=
\sum_{j=1}^{N}q_j^{(i)},
\qquad
A^{(i)}
=
\sum_{j=1}^{N}a_j^{(i)}.
\label{eq:global_local_preservation}
\end{equation}

\textit{(ii) Anchored signed-gradient preservation.}
For $a_j^{(i)}<0$, the negative branch in
Eq.~\ref{eq:token_dual_branch} is lower bounded and admits the finite
minimizer $v_{\mathrm{neg},j}^{(i)}$. Moreover, for either branch,
at the sampling-model anchor,
\begin{equation}
\left.
\nabla_{v_{\theta,j}^{(i)}}\ell_j^{(i)}
\right|_{v_{\theta,j}^{(i)}=v_{\mathrm{old},j}^{(i)}}
=
2a_j^{(i)}
\left(
v_{\mathrm{old},j}^{(i)}-v_j^{\star,(i)}
\right),
\label{eq:signed_gradient_preservation}
\end{equation}
which is exactly the gradient of the formal signed objective
$a_j^{(i)}
\|v_{\theta,j}^{(i)}-v_j^{\star,(i)}\|_2^2$
at the same anchor.
\end{proposition}

See App.~\ref{app:proof} for the proof. For negative attributions, the gradients agree only at the anchor. Away from the anchor, the negative branch pulls the prediction toward the finite target in Eq.~\ref{eq:negative_target}. Refreshing the sampling model at each online round restores gradient agreement at the current model's predictions.

\textbf{Overall objective.}
The TopoFT objective for a candidate group can be written as
$
\mathcal{L}_{\mathrm{TopoFT}}
=
\frac{1}{K}\sum_{i=1}^{K}\sum_{j=1}^{N}\ell_{j}^{(i)},
$
where all $K$ candidates share the same Stage-1 sparse structure and thus the
same $N$ active shape-SLat tokens.
For mini-batches spanning conditions, we sum token losses within each sample and average the sums over samples (Algorithm~\ref{alg:online_ft_details}).
The online procedure is summarized in
Algorithm~\ref{alg:online_ft}.

\begin{algorithm}[t]
\caption{Topology-Aware Online Post-Training (TopoFT)}
\label{alg:online_ft}

\begin{algorithmic}[1]
\Require Pretrained Stage-2 flow model $\theta_{\mathrm{ref}}$,
frozen Stage-1 and Stage-3, conditioning dataset $\mathcal{C}$,
cached reference pairs $\{(\mathcal{S},\mathcal{M}^{\mathrm{ref}})\}$,
group size $K$, learning rate $\eta$

\State $\theta\gets\theta_{\mathrm{ref}}$

\For{each online round}

    \State Freeze a copy of the current model:
    $\theta_{\mathrm{old}}\gets\theta$

    \For{each sampled condition $c\sim\mathcal{C}$}

        \State Retrieve cached
        $(\mathcal{S},\mathcal{M}^{\mathrm{ref}})$

       \State Sample
          $x_0^{(i)}
          \sim p_{\theta_{\mathrm{old}}}(\cdot\mid c,\mathcal{S})$,
          $i=1,\ldots,K$

        \State Decode $\{x_0^{(i)}\}_{i=1}^{K}$ and compute
        regularized topology costs
        $\{D^{(i)}\}_{i=1}^{K}$ using $\mathcal{M}^{\mathrm{ref}}$

        \State Compute token cost contributions $\{q^{(i)}_{j}\}$ and token attributions $\{a^{(i)}_{j}\}$
        using Sec.~\ref{sec:token_credit}

        \State Store
        $\{c,\mathcal{S},x_0^{(i)},(a^{(i)}_{j})_{j=1}^{N}\}_{i=1}^{K}$

    \EndFor

    \For{each mini-batch}

        \State Construct flow-matching pairs
        $(x_t^{(i)},v^{\star,(i)})$

        \State Compute the anchored dual-branch objective
        using Sec.~\ref{sec:dual_branch}

        \State Update
        $\theta\gets\theta-\eta\nabla_\theta
        \mathcal{L}_{\mathrm{TopoFT}}$

    \EndFor

\EndFor

\Statex \textbf{Output:} Fine-tuned Stage-2 flow model $\theta$

\end{algorithmic}
\end{algorithm}
\section{Experiments}
\label{sec:experiments}

We test whether TopoFT reduces topology irregularities on unseen object domains, preserves geometric fidelity, and improves downstream mesh processing. We also test whether the method transfers to a second generator.

\subsection{Experimental Setup}
\label{sec:experimental_setup}

\textbf{Training.}
We fine-tune the Stage-2 flow model of TRELLIS.2-4B~\citep{trellis2} (TRELLIS.2 hereafter) using a training pool of 30,000 conditioning images rendered from 5,000 aesthetically filtered Objaverse-XL~\citep{objaversexl2023} objects, with six views per object.
An additional 200 disjoint objects are reserved for validation, with one randomly selected view per object.
For TopoFT (mesh) and TopoFT (token), we generate $K=8$ shape-SLat samples per image using the current Stage-2 flow model and a shared Stage-1 sparse structure.
All learned methods use the same data splits, optimization budget, and three training seeds. We use $(w_1,w_2,w_3,w_4)=(0.3,0.2,0.5,0.1)$ throughout all experiments,
with moderately greater emphasis on boundary edges due to their direct
relevance to surface closure and downstream slicing.
We keep these weights fixed across datasets; a sensitivity analysis is
provided in App.~\ref{app:weight_sensitivity}.
Other training details are in App.~\ref{app:training_configuration}.

\textbf{Training Runtime and Computational Cost.}
Training uses two NVIDIA RTX PRO 6000 Blackwell GPUs.
A complete training run takes 22.97 hours
of wall-clock time (approximately 45.94 GPU-hours).
Stage-2 sampling accounts for 57.2\% of training time. Mesh decoding and the remaining wait for topology evaluation together account for 9.0\% (App.~\ref{app:training_cost}).

\textbf{Baselines and model selection.}
We compare TopoFT with the pretrained TRELLIS.2 model and an offline DRO baseline adapted from DSO~\citep{dso2025}.
DSO optimizes samples generated offline by the pretrained Stage-2 flow model, whereas TopoFT continually regenerates samples from the evolving Stage-2 flow model.
For all learned methods, checkpoints are selected on the same held-out validation set.
Further details are in App.~\ref{app:validation_protocol} and App.~\ref{app:dso_details}.

\textbf{Test benchmarks and evaluation.}
We evaluate on four benchmarks spanning substantially different geometric domains: 1,000 real-scanned everyday objects from Google Scanned Objects (GSO)~\citep{gso2022}, 5,399 human-designed CAD models from the official Fusion 360 Gallery Segmentation test split~\citep{lambourne2021brepnet}, 5,911 category-diverse real-world objects from OmniObject3D~\citep{omniobject3d2023}, and 3,229 toy-shaped objects from Toys4K~\citep{stojanov2021using}.
For all four test benchmarks, each conditioning image is rendered from the corresponding ground-truth mesh.
For each test object, all methods use the same conditioning image, Stage-1 sparse structure, and Stage-2 generation seed.
For compactness, Tables~\ref{tab:geometric_fidelity} and~\ref{tab:downstream} report means only.
In the remaining result tables, learned methods are reported as mean$\pm$std over three training seeds, while pretrained TRELLIS.2 is evaluated once under the same paired protocol.

\subsection{Generalization of Topology Regularization}
\label{sec:main_topology}

\textbf{Main topology results.}
Table~\ref{tab:main_topology} compares pretrained TRELLIS.2, DSO, and TopoFT. We refer to the full method as TopoFT (token) when comparing variants.
Relative to pretrained TRELLIS.2, TopoFT (token) achieves a $3.3\times$--$5.5\times$ reduction in NME, a $5.3\times$--$21.7\times$ reduction in NMV, and a $1.8\times$--$3.1\times$ reduction in BND.
TopoFT (token) also consistently outperforms the DSO baseline across all benchmarks and topology metrics.
These results show that the topology improvements generalize across distinct geometric domains and different types of topology irregularities.
Absolute irregularity counts are reported in App.~\ref{app:absolute_counts}, and additional qualitative comparisons of mesh topology are in App.~\ref{app:qualitative}.
\begin{table*}[t]
\centering
\small
\setlength{\tabcolsep}{5pt}
\renewcommand{\arraystretch}{1.08}
\caption{
\textbf{Mesh generalization results.}
We report normalized ratios (\textperthousand) of NME, NMV, and BND.
Parentheses give the pretrained mean divided by the corresponding method mean.
}
\label{tab:main_topology}

\begin{tabular}{@{}llccc@{}}
\toprule
Dataset & Method
& NME (\textperthousand) $\downarrow$
& NMV (\textperthousand) $\downarrow$
& BND (\textperthousand) $\downarrow$ \\
\midrule

\multirow{6}{*}{GSO}
& TRELLIS.2
& 13.20
& 0.88
& 10.23 \\
& DSO
& $9.30 \pm 0.34$ {\footnotesize $(1.4\times)$}
& $0.48 \pm 0.02$ {\footnotesize $(1.8\times)$}
& $9.39 \pm 0.20$ {\footnotesize $(1.1\times)$} \\
& Positive Branch
& $12.39 \pm 0.25$ {\footnotesize $(1.1\times)$}
& $0.87 \pm 0.01$ {\footnotesize $(1.0\times)$}
& $10.24 \pm 0.06$ {\footnotesize $(1.0\times)$} \\
& Negative Branch
& $8.59 \pm 0.39$ {\footnotesize $(1.5\times)$}
& $0.44 \pm 0.06$ {\footnotesize $(2.0\times)$}
& $7.81 \pm 0.25$ {\footnotesize $(1.3\times)$} \\
& \tft (mesh)
& $5.65 \pm 0.09$ {\footnotesize $(2.3\times)$}
& $0.33 \pm 0.03$ {\footnotesize $(2.7\times)$}
& $6.84 \pm 0.26$ {\footnotesize $(1.5\times)$} \\
& \tft (token)
& $\mathbf{3.59 \pm 0.44}$ {\footnotesize $(3.7\times)$}
& $\mathbf{0.10 \pm 0.06}$ {\footnotesize $(8.8\times)$}
& $\mathbf{5.23 \pm 0.83}$ {\footnotesize $(2.0\times)$} \\
\midrule

\multirow{6}{*}{\shortstack{Fusion\\360}}
& TRELLIS.2
& 7.46
& 0.21
& 4.99 \\
& DSO
& $4.77 \pm 0.22$ {\footnotesize $(1.6\times)$}
& $0.16 \pm 0.01$ {\footnotesize $(1.3\times)$}
& $5.20 \pm 0.23$ {\footnotesize $(1.0\times)$} \\
& Positive Branch
& $6.73 \pm 0.12$ {\footnotesize $(1.1\times)$}
& $0.20 \pm 0.01$ {\footnotesize $(1.1\times)$}
& $4.94 \pm 0.08$ {\footnotesize $(1.0\times)$} \\
& Negative Branch
& $4.42 \pm 0.26$ {\footnotesize $(1.7\times)$}
& $0.12 \pm 0.01$ {\footnotesize $(1.8\times)$}
& $3.95 \pm 0.10$ {\footnotesize $(1.3\times)$} \\
& \tft (mesh)
& $2.97 \pm 0.02$ {\footnotesize $(2.5\times)$}
& $0.10 \pm 0.01$ {\footnotesize $(2.1\times)$}
& $3.39 \pm 0.07$ {\footnotesize $(1.5\times)$} \\
& \tft (token)
& $\mathbf{2.23 \pm 0.27}$ {\footnotesize $(3.3\times)$}
& $\mathbf{0.04 \pm 0.02}$ {\footnotesize $(5.3\times)$}
& $\mathbf{2.75 \pm 0.18}$ {\footnotesize $(1.8\times)$} \\
\midrule

\multirow{6}{*}{\shortstack{Omni\\Object3D}}
& TRELLIS.2
& 20.96
& 1.30
& 14.89 \\
& DSO
& $11.40 \pm 0.43$ {\footnotesize $(1.8\times)$}
& $0.52 \pm 0.02$ {\footnotesize $(2.5\times)$}
& $11.10 \pm 0.40$ {\footnotesize $(1.3\times)$} \\
& Positive Branch
& $19.52 \pm 0.27$ {\footnotesize $(1.1\times)$}
& $1.35 \pm 0.03$ {\footnotesize $(1.0\times)$}
& $15.24 \pm 0.20$ {\footnotesize $(1.0\times)$} \\
& Negative Branch
& $10.64 \pm 1.06$ {\footnotesize $(2.0\times)$}
& $0.45 \pm 0.09$ {\footnotesize $(2.9\times)$}
& $9.33 \pm 0.75$ {\footnotesize $(1.6\times)$} \\
& \tft (mesh)
& $5.86 \pm 0.13$ {\footnotesize $(3.6\times)$}
& $0.24 \pm 0.00$ {\footnotesize $(5.4\times)$}
& $6.94 \pm 0.22$ {\footnotesize $(2.1\times)$} \\
& \tft (token)
& $\mathbf{3.81 \pm 0.55}$ {\footnotesize $(5.5\times)$}
& $\mathbf{0.06 \pm 0.04}$ {\footnotesize $(21.7\times)$}
& $\mathbf{4.77 \pm 0.97}$ {\footnotesize $(3.1\times)$} \\
\midrule

\multirow{6}{*}{Toys4K}
& TRELLIS.2
& 20.65
& 1.26
& 12.29 \\
& DSO
& $13.25 \pm 0.44$ {\footnotesize $(1.6\times)$}
& $0.88 \pm 0.04$ {\footnotesize $(1.4\times)$}
& $12.06 \pm 0.22$ {\footnotesize $(1.0\times)$} \\
& Positive Branch
& $19.38 \pm 0.24$ {\footnotesize $(1.1\times)$}
& $1.29 \pm 0.01$ {\footnotesize $(1.0\times)$}
& $12.46 \pm 0.03$ {\footnotesize $(1.0\times)$} \\
& Negative Branch
& $13.04 \pm 0.73$ {\footnotesize $(1.6\times)$}
& $0.83 \pm 0.09$ {\footnotesize $(1.5\times)$}
& $10.43 \pm 0.36$ {\footnotesize $(1.2\times)$} \\
& \tft (mesh)
& $9.67 \pm 0.17$ {\footnotesize $(2.1\times)$}
& $0.76 \pm 0.03$ {\footnotesize $(1.7\times)$}
& $9.65 \pm 0.21$ {\footnotesize $(1.3\times)$} \\
& \tft (token)
& $\mathbf{5.44 \pm 1.12}$ {\footnotesize $(3.8\times)$}
& $\mathbf{0.23 \pm 0.15}$ {\footnotesize $(5.5\times)$}
& $\mathbf{6.77 \pm 1.36}$ {\footnotesize $(1.8\times)$} \\
\bottomrule

\end{tabular}
\end{table*}

\textbf{Effect of mesh-to-token attribution.}
TopoFT (mesh) uses the same topology signal and anchored dual-branch
objective as TopoFT (token) but uniformly assigns $A^{(i)}/N$ to all
tokens instead of using token attributions $a_j^{(i)}$.
Relative to TopoFT (mesh), TopoFT (token) reduces NME by
$1.3\times$--$1.8\times$, NMV by $2.5\times$--$4.0\times$, and BND by
$1.2\times$--$1.5\times$.
These results demonstrate the benefit of spatially localized topology feedback.

\textbf{Effect of the anchored dual-branch objective.}
We compare TopoFT (token) with Positive Branch, which retains only the loss
for non-negative token attributions, and Negative Branch, which
retains only the anchored loss for negative token attributions.
All variants use the same online sampling budget, token-attribution
procedure, and training hyperparameters.
Combining both branches further reduces NME by $2.0\times$--$2.8\times$,
NMV by $3.0\times$--$7.5\times$, and BND by $1.4\times$--$2.0\times$
relative to Negative Branch.
Compared with pretrained TRELLIS.2, Negative Branch improves all three metrics on every benchmark. Positive Branch alone leaves BND near the pretrained level.

\subsection{Geometric Fidelity}
\label{sec:geometric_fidelity}

To account for orientation differences, we normalize point sets by RMS scale and align predictions to references using FPFH-based RANSAC followed by rigid ICP. We use this alignment only for geometric evaluation.
As shown in Tab.~\ref{tab:geometric_fidelity}, TopoFT preserves the geometric fidelity of pretrained TRELLIS.2, with small improvements across all three metrics.
These results indicate that the reduction in topology irregularity does not introduce an evident geometry--topology trade-off under our evaluation protocol.
Additional F-score results are provided in App.~\ref{app:geometry_results}, and detailed evaluation protocols are in App.~\ref{app:geometry_evaluation}.
Mesh-complexity statistics are reported in App.~\ref{app:mesh_complexity} and confirm that the topology improvements are not obtained through substantial changes in mesh complexity.
\begin{table*}[t]
\centering
\small
\setlength{\tabcolsep}{5.5pt}
\renewcommand{\arraystretch}{1.05}
\caption{
\textbf{Geometric fidelity of pretrained TRELLIS.2 and TopoFT.}
We report Chamfer distance, P95 distance, and F-score@0.05.
}
\label{tab:geometric_fidelity}

\begin{tabular}{@{}lcccccc@{}}
\toprule
& \multicolumn{2}{c}{Chamfer ($\times 10^{-2}$) $\downarrow$}
& \multicolumn{2}{c}{P95 ($\times 10^{-2}$) $\downarrow$}
& \multicolumn{2}{c}{F-score@0.05 (\%) $\uparrow$} \\
\cmidrule(lr){2-3}
\cmidrule(lr){4-5}
\cmidrule(l){6-7}
Dataset
& TRELLIS.2 & \tft
& TRELLIS.2 & \tft
& TRELLIS.2 & \tft \\
\midrule

GSO
& 3.52 & \textbf{3.49}
& 12.61 & \textbf{12.52}
& 80.51 & \textbf{80.86} \\

Fusion 360
& 4.10 & \textbf{4.03}
& 15.40 & \textbf{15.12}
& 77.11 & \textbf{77.52} \\

OmniObject3D
& 2.32 & \textbf{2.31}
& 7.69 & \textbf{7.63}
& 89.89 & \textbf{89.93} \\

Toys4K
& 3.25 & \textbf{3.24}
& 11.85 & \textbf{11.73}
& 82.71 & \textbf{82.88} \\

\bottomrule
\end{tabular}
\end{table*}

\subsection{Downstream Mesh Processing}
\label{sec:downstream}

We next examine whether the topological improvements of TopoFT translate into practical benefits for downstream mesh processing. We consider two applications—quadric error metric (QEM) mesh simplification~\citep{garland1997qem} and 3D printing slicing via CuraEngine~\citep{curaengine}—both applied directly to the generated meshes without any topology repair.
For QEM, we report the target-reaching rate under a 10\% face-count target and the achieved face ratio after simplification.
For Cura slicing, we report the open-wall ratio (OWR) using a $0.1\,\mathrm{mm}$ endpoint-gap threshold and the affected-layer ratio (AL), defined as the fraction of slicing layers containing at least one open-wall artifact.

\begin{figure*}[t]
    \centering
    \includegraphics[width=\textwidth]{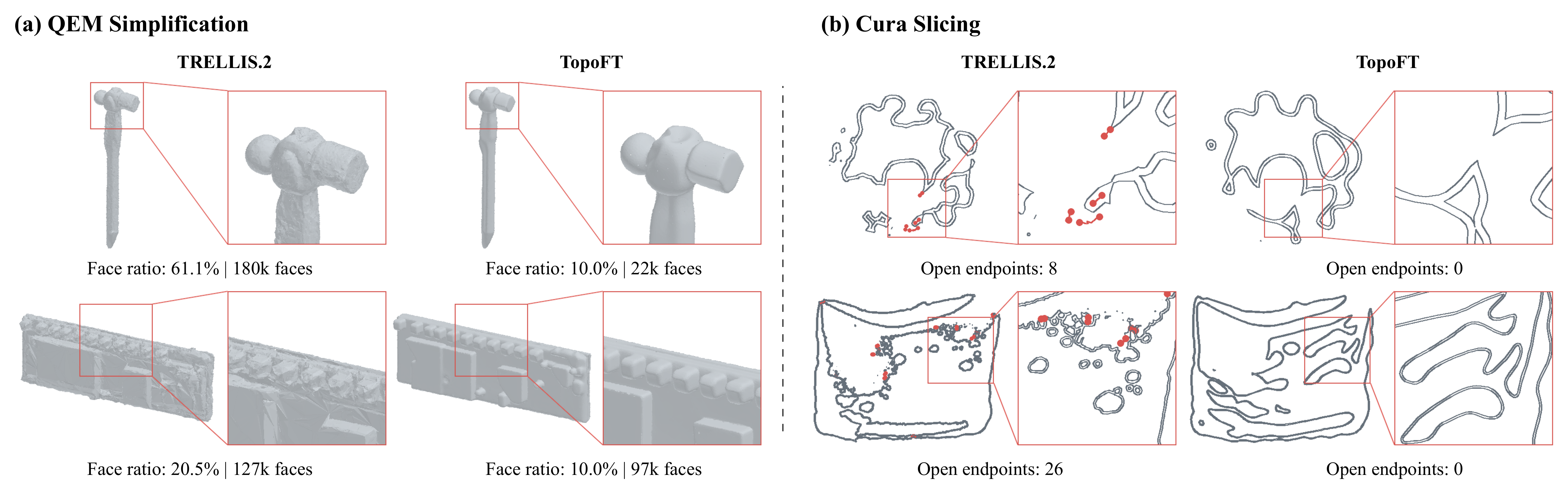}

    \caption{
    \textbf{Downstream mesh processing.}
    Compared with pretrained TRELLIS.2, TopoFT improves QEM simplification and reduces open-wall artifacts during Cura slicing. \textbf{Zoom in for details}.
    }
    \label{fig:downstream_qualitative}
\end{figure*}

As shown in Tab.~\ref{tab:downstream}, TopoFT reaches the QEM simplification target more reliably, produces face ratios closer to the prescribed 10\% target, and substantially reduces both open-wall artifacts and the fraction of affected slicing layers.
Table~\ref{tab:downstream} reports QEM results for valid completed runs. Counting failures as misses across all attempts yields target-reaching rates of 52.66--90.81\% for TRELLIS.2 and 95.75--99.30\% for TopoFT (App.~\ref{app:qem_reliability}).
Complete results for all compared methods and additional downstream metrics are in App.~\ref{app:downstream_results}.
Experimental settings, implementation details, and metric definitions are in App.~\ref{app:downstream_evaluation}.
Representative examples are shown in Fig.~\ref{fig:downstream_qualitative}.

\begin{table*}[t]
\centering
\small
\setlength{\tabcolsep}{3pt}
\renewcommand{\arraystretch}{1.08}
\caption{
\textbf{Downstream mesh processing.}
Comparison between pretrained TRELLIS.2 and TopoFT (token) on QEM simplification and Cura slicing.
For QEM, the target face ratio is 10\%.
}
\label{tab:downstream}

\begin{tabular}{@{}lcccccccc@{}}
\toprule
& \multicolumn{4}{c}{QEM simplification}
& \multicolumn{4}{c}{Cura slicing} \\
\cmidrule(lr){2-5}
\cmidrule(l){6-9}

& \multicolumn{2}{c}{Target reached (\%) $\uparrow$}
& \multicolumn{2}{c}{Face ratio (\%)$\downarrow$}
& \multicolumn{2}{c}{OWR (\%) $\downarrow$}
& \multicolumn{2}{c}{AL (\%) $\downarrow$} \\
\cmidrule(lr){2-3}
\cmidrule(lr){4-5}
\cmidrule(lr){6-7}
\cmidrule(l){8-9}

Dataset
& TRELLIS.2 &  \tft 
& TRELLIS.2 &  \tft 
& TRELLIS.2 &  \tft 
& TRELLIS.2 &  \tft  \\
\midrule

GSO
& 73.90 & \textbf{98.83}
& 12.23 & \textbf{10.05}
& 22.92 & \textbf{14.46}
& 49.35 & \textbf{36.17} \\

Fusion 360
& 90.98 & \textbf{99.44}
& 11.22 & \textbf{10.05}
& 16.65 & \textbf{9.43}
& 29.68 & \textbf{19.94} \\

OmniObject3D
& 52.68 & \textbf{99.33}
& 14.70 & \textbf{10.04}
& 15.65 & \textbf{7.98}
& 30.41 & \textbf{18.96} \\

Toys4K
& 62.09 & \textbf{95.75}
& 14.79 & \textbf{10.25}
& 21.90 & \textbf{11.83}
& 41.34 & \textbf{29.12} \\

\bottomrule
\end{tabular}
\end{table*}

\subsection{Applicability Beyond TRELLIS.2}
\label{sec:lato2}
To evaluate the applicability of TopoFT beyond TRELLIS.2, we apply it to LATO.2~\citep{long2026lato2}. Unlike TRELLIS.2, LATO.2 uses V-Flow to generate vertex positions and T-Flow to predict their connectivity.
We fine-tune only T-Flow. Each T-Flow token corresponds to a vertex, so we assign each non-manifold vertex contribution to its token and split each edge contribution equally between its endpoint tokens.
We then apply the same anchored dual-branch objective to the token velocities.

\begin{table}[ht]
\centering
\caption{
\textbf{LATO.2 on GSO with the same predicted vertices for both models.}
On GSO, the normalized ratios of NME, NMV, and BND are higher for LATO.2 than for TRELLIS.2. We therefore report these ratios as percentages (\%) instead of the per mille values (\textperthousand) used in Table~\ref{tab:main_topology}.
}
\label{tab:lato2}
\small
\setlength{\tabcolsep}{3pt}
\resizebox{\linewidth}{!}{%
\begin{tabular}{@{}lcccccc@{}}
\toprule
 & \multicolumn{3}{c}{Topology} & \multicolumn{3}{c}{Geometric fidelity} \\
\cmidrule(lr){2-4}\cmidrule(lr){5-7}
Method & NME (\%) $\downarrow$ & NMV (\%) $\downarrow$ & BND (\%) $\downarrow$ & Chamfer ($\times 10^{-2}$) $\downarrow$ & P95 ($\times 10^{-2}$) $\downarrow$ & F-score@0.01 (\%) $\uparrow$ \\
\midrule
Pretrained & 13.09 & 1.21 & 4.42 & 0.61 & 1.20 & 89.59 \\
\textbf{TopoFT} & \textbf{5.47} & \textbf{0.26} & \textbf{1.43} & \textbf{0.60} & \textbf{1.15} & \textbf{90.39} \\
\bottomrule
\end{tabular}}
\end{table}

On GSO, we hold the predicted vertex positions and initial noise fixed across both models to isolate changes in connectivity (App.~\ref{app:topoft-lato2}).
As shown in Table~\ref{tab:lato2}, TopoFT reduces NME from 13.09\% to 5.47\%, NMV from 1.21\% to 0.26\%, and BND from 4.42\% to 1.43\%. All three geometric fidelity metrics improve slightly. These results show that TopoFT remains effective under a different mesh representation and generation architecture.

\section{Conclusion}

We presented TopoFT, an online post-training framework that improves the topological regularity of pretrained latent 3D generators without changing their representation or decoder.
A controlled diagnosis identifies Stage-2 shape-SLat generation as a major source of topology irregularity, motivating mesh-to-token topology attribution and anchored dual-branch flow optimization.
TopoFT substantially reduces topology irregularity across datasets while preserving geometric fidelity, and improves downstream mesh simplification and slicing.
It does not enforce strict manifoldness, leaving hard topology guarantees for future work.
\section*{Acknowledgments}
This work was supported in part by the Natural Science Foundation of Shandong Province (No. ZR2024MF101), the Young Expert of Taishan Scholars (No. tsqn202312026), and the National Natural Science Foundation of China (Nos. 62476154, U23A20389).
\section*{AI Use Statement}

OpenAI ChatGPT (GPT-5.6 Sol) was used as an assistive tool during this work.
ChatGPT was used primarily for language editing and literature search assistance.
References suggested during AI-assisted literature search were manually checked against the original sources before being included in the manuscript.

All final methodological choices, experimental protocols, evaluation criteria, and interpretations were determined by the authors.
AI-assisted text, citations, and suggestions were reviewed and verified before inclusion.
All reported experiments and numerical results were obtained by executing the authors' experimental pipelines.

\bibliographystyle{iclr2027_conference}
\bibliography{references}

\newpage
\appendix

\section{Additional Experimental Results}
\subsection{Absolute Irregularity Counts}
\label{app:absolute_counts}

The main paper reports normalized topology-irregularity ratios to account for differences in mesh complexity across objects and benchmarks.
For completeness, Table~\ref{tab:absolute_topology_counts} reports the corresponding absolute numbers of non-manifold edges (NME), non-manifold vertices (NMV), and boundary edges (BND).
All statistics are computed on the same unrepaired raw indexed meshes used in the main topology evaluation.
For learned methods, we report mean $\pm$ standard deviation over three independent training runs.
The absolute counts exhibit the same overall trend as the normalized ratios in Table~\ref{tab:main_topology}, with TopoFT (token) achieving the lowest mean irregularity counts across all four benchmarks.

\begin{table*}[ht]
\centering
\small
\setlength{\tabcolsep}{6pt}
\renewcommand{\arraystretch}{1.05}
\caption{
Absolute mesh-topology irregularity counts.
We report the average numbers of non-manifold edges (NME), non-manifold vertices (NMV), and boundary edges (BND) per generated mesh.
Learned methods are reported as mean $\pm$ standard deviation over three training seeds.
}
\label{tab:absolute_topology_counts}

\begin{tabular}{@{}llccc@{}}
\toprule
Dataset & Method
& NME Count $\downarrow$
& NMV Count $\downarrow$
& BND Count $\downarrow$ \\
\midrule

\multirow{4}{*}{GSO}
& TRELLIS.2 & 20,882 & 434 & 17,221 \\
& DSO & $14,710 \pm 684$ & $220 \pm 9$ & $15,517 \pm 466$ \\
& \tft (mesh) & $8,444 \pm 86$ & $133 \pm 13$ & $11,056 \pm 495$ \\
& \tft (token) & $\mathbf{5,817 \pm 641}$ & $\mathbf{47 \pm 17}$ & $\mathbf{9,178 \pm 696}$ \\
\midrule

\multirow{4}{*}{\shortstack{Fusion\\360}}
& TRELLIS.2 & 9,175 & 94 & 6,557 \\
& DSO & $5,984 \pm 441$ & $68 \pm 6$ & $6,659 \pm 408$ \\
& \tft (mesh) & $3,708 \pm 60$ & $43 \pm 3$ & $3,876 \pm 149$ \\
& \tft (token) & $\mathbf{2,883 \pm 318}$ & $\mathbf{15 \pm 3}$ & $\mathbf{3,313 \pm 315}$ \\
\midrule

\multirow{4}{*}{\shortstack{Omni\\Object3D}}
& TRELLIS.2 & 52,756 & 1,023 & 34,398 \\
& DSO & $25,427 \pm 1,104$ & $389 \pm 14$ & $25,166 \pm 1,005$ \\
& \tft (mesh) & $12,377 \pm 239$ & $179 \pm 4$ & $15,362 \pm 517$ \\
& \tft (token) & $\mathbf{8,479 \pm 1,122}$ & $\mathbf{40 \pm 21}$ & $\mathbf{11,094 \pm 1,841}$ \\
\midrule

\multirow{4}{*}{Toys4K}
& TRELLIS.2 & 40,539 & 802 & 21,020 \\
& DSO & $23,460 \pm 1,342$ & $511 \pm 33$ & $20,037 \pm 494$ \\
& \tft (mesh) & $16,368 \pm 415$ & $419 \pm 14$ & $15,580 \pm 302$ \\
& \tft (token) & $\mathbf{8,501 \pm 1,825}$ & $\mathbf{111 \pm 63}$ & $\mathbf{11,005 \pm 1,040}$ \\
\bottomrule
\end{tabular}
\end{table*}

\subsection{Mesh Complexity Statistics}
\label{app:mesh_complexity}

Table~\ref{tab:mesh_complexity_stats} reports mesh-complexity ratios relative to the corresponding pretrained TRELLIS.2 outputs.
Following the notation used in the complexity-preserving regularization, we denote the vertex, edge, and face sets of a generated mesh by
$\mathcal{V}$, $\mathcal{E}$, and $\mathcal{F}$.
For evaluation, the corresponding pretrained TRELLIS.2 output is used as the reference, with sets
$\mathcal{V}^{\mathrm{ref}}$, $\mathcal{E}^{\mathrm{ref}}$, and $\mathcal{F}^{\mathrm{ref}}$.
We report
\begin{equation}
R_V
=
\frac{|\mathcal{V}|}{|\mathcal{V}^{\mathrm{ref}}|},
\qquad
R_E
=
\frac{|\mathcal{E}|}{|\mathcal{E}^{\mathrm{ref}}|},
\qquad
R_F
=
\frac{|\mathcal{F}|}{|\mathcal{F}^{\mathrm{ref}}|}.
\end{equation}
In particular, $R_E$ corresponds directly to the edge-count ratio used by the complexity-preserving regularizer in Eq.~\ref{eq:complexity_regularization}.
Ratios close to $1.0$ indicate that the mesh complexity of the pretrained generator is largely preserved.
These results indicate that the topology improvements are not accompanied by substantial reductions in average mesh complexity.

\begin{table*}[t]
\centering
\small
\setlength{\tabcolsep}{6pt}
\renewcommand{\arraystretch}{1.05}
\caption{
Mesh complexity relative to the corresponding pretrained TRELLIS.2 outputs.
$R_V$, $R_E$, and $R_F$ denote the vertex-, edge-, and face-count ratios with respect to the pretrained reference meshes.
Learned methods are reported as mean $\pm$ standard deviation over three training seeds.
Values closer to $1.0$ indicate better preservation of the pretrained mesh complexity.
}
\label{tab:mesh_complexity_stats}
\begin{tabular}{@{}llccc@{}}
\toprule
Dataset & Method
& $R_V$
& $R_E$
& $R_F$ \\
\midrule

\multirow{3}{*}{GSO}
& DSO & $0.977 \pm 0.009$ & $0.973 \pm 0.009$ & $0.972 \pm 0.009$ \\
& \tft (mesh) & $\mathbf{0.986 \pm 0.002}$ & $\mathbf{0.981 \pm 0.002}$ & $0.979 \pm 0.002$ \\
&\tft (token) & $1.027 \pm 0.037$ & $1.021 \pm 0.037$ & $\mathbf{1.019 \pm 0.037}$ \\
\midrule

\multirow{3}{*}{\shortstack{Fusion\\360}}
& DSO & $0.986 \pm 0.011$ & $0.982 \pm 0.012$ & $0.981 \pm 0.012$ \\
& \tft (mesh) & $\mathbf{0.993 \pm 0.002}$ & $\mathbf{0.990 \pm 0.002}$ & $\mathbf{0.989 \pm 0.002}$ \\
&\tft (token) & $1.049 \pm 0.053$ & $1.045 \pm 0.053$ & $1.043 \pm 0.053$ \\
\midrule

\multirow{3}{*}{\shortstack{Omni\\Object3D}}
& DSO & $0.985 \pm 0.006$ & $0.976 \pm 0.007$ & $0.971 \pm 0.007$ \\
& \tft (mesh) & $0.984 \pm 0.001$ & $0.973 \pm 0.001$ & $0.968 \pm 0.001$ \\
&\tft (token) & $\mathbf{0.997 \pm 0.010}$ & $\mathbf{0.985 \pm 0.010}$ & $\mathbf{0.979 \pm 0.011}$ \\
\midrule

\multirow{3}{*}{Toys4K}
& DSO & $0.978 \pm 0.012$ & $0.967 \pm 0.013$ & $0.961 \pm 0.013$ \\
& \tft (mesh) & $0.988 \pm 0.001$ & $0.976 \pm 0.001$ & $0.968 \pm 0.001$ \\
&\tft (token) & $\mathbf{1.001 \pm 0.019}$ & $\mathbf{0.984 \pm 0.018}$ & $\mathbf{0.975 \pm 0.018}$ \\
\bottomrule
\end{tabular}
\end{table*}

\subsection{Within-Group Topology Cost Variation and Attribution Magnitudes}
\label{app:cost_variation}

\begin{figure}[ht]
    \centering
    \includegraphics[width=0.7\linewidth]{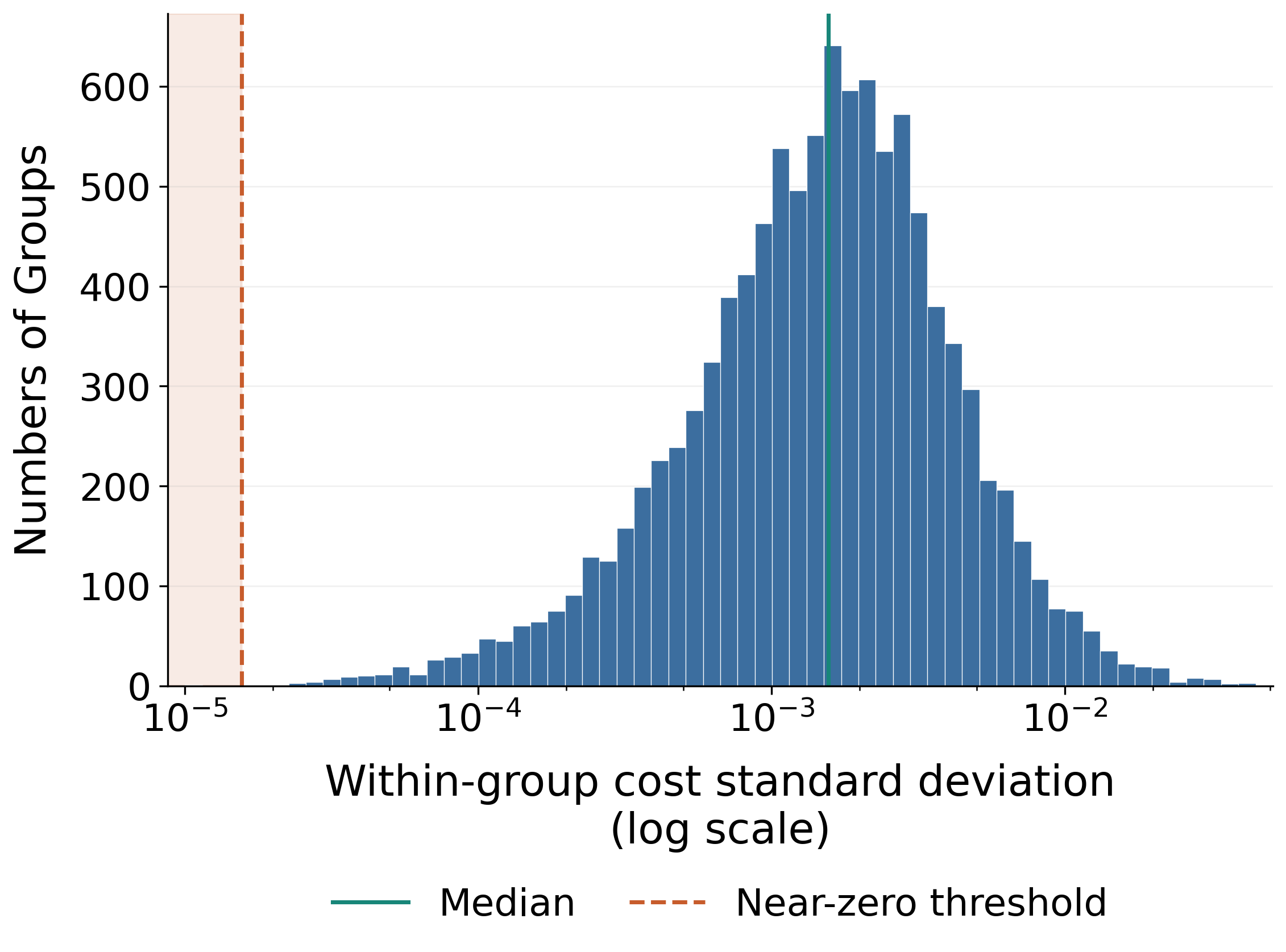}
    \caption{
    \textbf{Distribution of within-group topology-cost variation.}
    Each group contains eight candidates sampled under the same condition.
    We compute the standard deviation of topology cost within each group
    and show its distribution across groups.
    }
    \label{fig:cost_std_distribution}
\end{figure}

For each group of eight candidates sampled under the same condition,
we compute the standard deviation (SD) of their topology costs.
Figure~\ref{fig:cost_std_distribution} shows the distribution of
within-group cost SD, and Table~\ref{tab:cost_variation} reports
its quartiles.

\begin{table}[t]
\centering
\small
\setlength{\tabcolsep}{8pt}
\renewcommand{\arraystretch}{1.08}
\caption{
\textbf{Within-group topology-cost variation.}
Quartiles of the cost SD across groups, each containing eight candidates.
}
\label{tab:cost_variation}
\begin{tabular}{@{}ccc@{}}
\toprule
P25 & Median & P75 \\
\midrule
$7.69\times10^{-4}$
& $1.57\times10^{-3}$
& $2.86\times10^{-3}$ \\
\bottomrule
\end{tabular}
\end{table}

Let $\sigma_g$ denote the cost SD of group $g$.
We define near-zero variation as $\sigma_g<\tau_{\mathrm{nz}}$, where
$\tau_{\mathrm{nz}}=0.01\times\operatorname{median}_g(\sigma_g)
\approx1.57\times10^{-5}$.
Only $0.0381\%$ of groups satisfy this criterion.
For each group, we also compute the coefficient of variation (CV) as its cost standard deviation divided by its mean cost. The median CV across groups is $1.38\times10^{-1}$.
Table~\ref{tab:attribution_magnitudes} reports the mean absolute token
attribution magnitudes for groups with and without near-zero cost variation.

\begin{table}[t]
\centering
\small
\setlength{\tabcolsep}{6pt}
\renewcommand{\arraystretch}{1.08}
\caption{
\textbf{Token attribution magnitudes by within-group cost SD.}
Group fractions and mean absolute token attribution magnitudes.
The threshold $\tau_{\mathrm{nz}}$ is $0.01$ times the median group SD.
}
\label{tab:attribution_magnitudes}
\begin{tabular}{@{}lcc@{}}
\toprule
Cost SD & Groups (\%) & Mean $|a|$ \\
\midrule
$\sigma_g<\tau_{\mathrm{nz}}$
& 0.0381
& $4.28\times10^{-3}$ \\
$\sigma_g\geq\tau_{\mathrm{nz}}$
& 99.9619
& $4.88\times10^{-3}$ \\
\bottomrule
\end{tabular}
\end{table}

Near-zero-variation groups are rare, and their mean absolute token
attribution magnitudes are comparable to those of the remaining groups.

\subsection{Effect of Complexity Regularization}
\label{app:complexity_regularization}

We further examine the role of the complexity-preserving regularization in TopoFT.
Specifically, we remove the complexity-preserving regularization term from the topology objective while keeping the remaining training settings unchanged.
On the validation set, we track the previously defined $R_V$, $R_E$, and $R_F$, together with the fraction of empty generated meshes.

\begin{figure*}[ht]
    \centering
    \includegraphics[width=\textwidth]{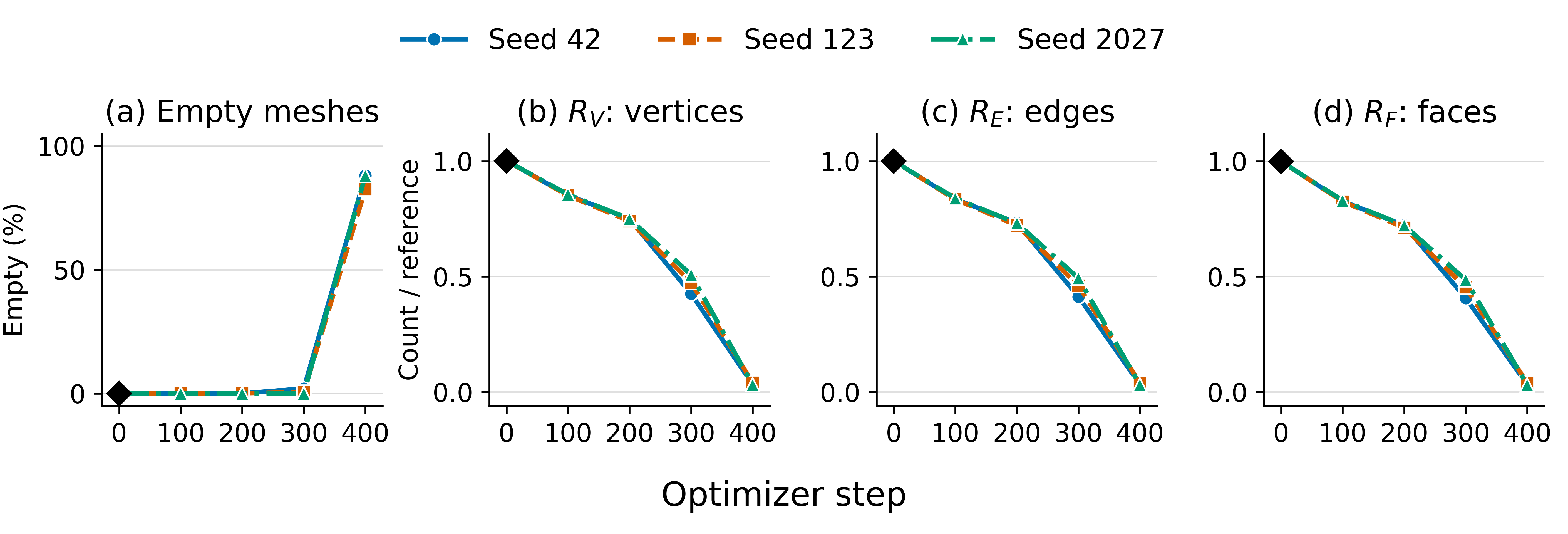}
    \caption{
    \textbf{Effect of removing complexity regularization.}
    We disable the mesh-complexity term and track training .
    (a) Fraction of empty generated meshes.
    (b--d) Vertex, edge, and face counts relative to the reference meshes.
    Without complexity regularization, all three complexity ratios progressively decrease and eventually approach zero, while the fraction of empty meshes increases sharply.
    The consistent behavior across seeds indicates a systematic complexity-collapse failure mode.
    }
    \label{fig:no_complexity_collapse}
\end{figure*}

As shown in Fig.~\ref{fig:no_complexity_collapse}, removing the complexity-preserving regularization leads to a consistent reduction in mesh complexity across all three training seeds.
The vertex, edge, and face ratios decrease progressively during optimization and approach zero at later training steps.
This degeneration is accompanied by a sharp increase in the fraction of empty meshes.
The closely aligned trajectories across the three seeds indicate that this behavior is consistent across training runs.

These results show that optimizing the normalized irregularity ratios without controlling mesh complexity can lead to a degenerate solution in which the model reduces topology defects by progressively removing geometric elements rather than correcting irregular connectivity.
The complexity-preserving regularization prevents this collapse by discouraging substantial deviations in mesh complexity from the pretrained generator.

\subsection{Geometric Fidelity Results}
\label{app:geometry_results}

We report the detailed geometric fidelity results for
pretrained TRELLIS.2 and TopoFT in
Table~\ref{tab:geometric_fidelity_full}.
The evaluation protocol and metric definitions are
provided in Appendix~\ref{app:geometry_evaluation}.

\begin{table*}[t]
\centering
\footnotesize
\setlength{\tabcolsep}{3pt}
\renewcommand{\arraystretch}{1.05}
\caption{
\textbf{Geometric fidelity.}
We report F-scores at three distance thresholds.
TopoFT results are reported as mean $\pm$ standard
deviation over three training seeds.
The best mean before rounding for each metric
on each benchmark is shown in bold.
}
\label{tab:geometric_fidelity_full}

\begin{tabular}{@{}llccc@{}}
\toprule
Dataset & Method
& F@0.005 (\%) $\uparrow$
& F@0.01 (\%) $\uparrow$
& F@0.02 (\%) $\uparrow$ \\
\midrule

\multirow{2}{*}{GSO}
& TRELLIS.2
& \textbf{6.80}
& \textbf{29.14}
& 59.09 \\
& \tft
& $6.59 \pm 0.13$
& $28.91 \pm 0.24$
& $\mathbf{59.37 \pm 0.10}$ \\
\midrule

\multirow{2}{*}{\shortstack{Fusion\\360}}
& TRELLIS.2
& 14.18
& 37.58
& 59.86 \\
& \tft
& $\mathbf{14.69 \pm 0.09}$
& $\mathbf{38.26 \pm 0.11}$
& $\mathbf{60.59 \pm 0.20}$ \\
\midrule

\multirow{2}{*}{\shortstack{Omni\\Object3D}}
& TRELLIS.2
& \textbf{9.29}
& \textbf{35.09}
& \textbf{67.86} \\
& \tft
& $8.89 \pm 0.28$
& $34.34 \pm 0.61$
& $67.64 \pm 0.33$ \\
\midrule

\multirow{2}{*}{Toys4K}
& TRELLIS.2
& \textbf{10.70}
& 34.59
& 62.33 \\
& \tft
& $10.60 \pm 0.22$
& $\mathbf{34.64 \pm 0.29}$
& $\mathbf{62.73 \pm 0.02}$ \\
\bottomrule

\end{tabular}
\end{table*}

\subsection{Complete Downstream Mesh Processing Results}
\label{app:downstream_results}
Tables~\ref{tab:qem} and~\ref{tab:cura} report the complete downstream results for QEM simplification and CuraEngine slicing across all four benchmarks.
The full results are consistent with the trends summarized in the main paper: TopoFT improves the reliability of QEM simplification and generally reduces slicing-related open-wall artifacts.
TopoFT (token) achieves the strongest overall downstream performance, while TopoFT (mesh) also consistently improves over the pretrained model and DSO.
\begin{table}[t]
\centering
\small
\setlength{\tabcolsep}{5pt}
\renewcommand{\arraystretch}{1.08}
\caption{
``Target reached'' denotes the fraction of valid completed QEM runs
whose final face count does not exceed the 10\% target.
Face ratio denotes the final-to-original face-count ratio, with values closer to 10\% being better.
The best result on each benchmark is shown in bold.
}
\label{tab:qem}

\begin{tabular}{@{}llcc@{}}
\toprule
Dataset & Method & Target reached (\%) $\uparrow$ & Face ratio (\%) \\
\midrule

\multirow{4}{*}{GSO}
& TRELLIS.2 & 73.90 & 12.23 \\
& DSO & $82.97 \pm 1.03$ & $10.99 \pm 0.06$ \\
& \tft (mesh) & $93.77 \pm 0.81$ & $10.39 \pm 0.03$ \\
& \tft (token) & $\mathbf{98.83 \pm 0.90}$ & $\mathbf{10.05 \pm 0.04}$ \\
\midrule

\multirow{4}{*}{\shortstack{Fusion\\360}}
& TRELLIS.2 & 90.98 & 11.22 \\
& DSO & $94.92 \pm 0.44$ & $10.48 \pm 0.03$ \\
& \tft (mesh) & $98.21 \pm 0.10$ & $10.17 \pm 0.01$ \\
& \tft (token) & $\mathbf{99.44 \pm 0.31}$ & $\mathbf{10.05 \pm 0.03}$ \\
\midrule

\multirow{4}{*}{\shortstack{Omni\\Object3D}}
& TRELLIS.2 & 52.68 & 14.70 \\
& DSO & $78.11 \pm 2.01$ & $11.25 \pm 0.10$ \\
& \tft (mesh) & $95.69 \pm 0.10$ & $10.30 \pm 0.01$ \\
& \tft (token) & $\mathbf{99.33 \pm 0.75}$ & $\mathbf{10.04 \pm 0.05}$ \\
\midrule

\multirow{4}{*}{Toys4K}
& TRELLIS.2 & 62.09 & 14.79 \\
& DSO & $73.14 \pm 1.35$ & $12.45 \pm 0.11$ \\
& \tft (mesh) & $83.83 \pm 0.60$ & $11.36 \pm 0.05$ \\
& \tft (token) & $\mathbf{95.75 \pm 3.48}$ & $\mathbf{10.25 \pm 0.27}$ \\
\bottomrule

\end{tabular}
\end{table}

\begin{table*}[t]
\centering
\small
\setlength{\tabcolsep}{4pt}
\renewcommand{\arraystretch}{1.08}
\caption{
\textbf{Cura slicing results.}
Valid denotes the fraction of meshes producing valid model toolpaths.
OCF denotes the open-contour-free rate.
OWR denotes the open-wall ratio under a $0.1\,\mathrm{mm}$ endpoint-gap threshold, and AL denotes the fraction of slicing layers containing at least one open-wall artifact.
Learned methods are reported as mean $\pm$ standard deviation over three training seeds.
The best mean on each benchmark is shown in bold.
}
\label{tab:cura}

\begin{tabular}{@{}llcccc@{}}
\toprule
Dataset & Method
& Valid (\%) $\uparrow$
& OCF (\%) $\uparrow$
& OWR (\%) $\downarrow$
& AL (\%) $\downarrow$ \\
\midrule

\multirow{4}{*}{GSO}
& TRELLIS.2 & 99.00 & 46.36 & 22.92 & 49.35 \\
& DSO & $99.47 \pm 0.15$ & $49.77 \pm 0.70$ & $20.33 \pm 0.21$ & $47.22 \pm 0.34$ \\
& \tft (mesh) & $99.53 \pm 0.23$ & $\mathbf{53.51 \pm 1.44}$ & $17.63 \pm 0.36$ & $41.60 \pm 0.70$ \\
& \tft (token) & $\mathbf{99.80 \pm 0.00}$ & $50.43 \pm 4.08$ & $\mathbf{14.46 \pm 1.22}$ & $\mathbf{36.17 \pm 2.57}$ \\
\midrule

\multirow{4}{*}{\shortstack{Fusion\\360}}
& TRELLIS.2 & 98.92 & 54.61 & 16.65 & 29.68 \\
& DSO & $98.85 \pm 0.06$ & $56.33 \pm 0.48$ & $15.13 \pm 0.26$ & $28.93 \pm 0.56$ \\
& \tft (mesh) & $99.21 \pm 0.15$ & $61.71 \pm 0.29$ & $12.01 \pm 0.04$ & $23.50 \pm 0.18$ \\
& \tft (token) & $\mathbf{99.43 \pm 0.15}$ & $\mathbf{63.98 \pm 1.50}$ & $\mathbf{9.43 \pm 0.50}$ & $\mathbf{19.94 \pm 0.52}$ \\
\midrule
\multirow{4}{*}{\shortstack{Omni\\Object3D}}
& TRELLIS.2 & 98.19 & 54.77 & 15.65 & 30.41 \\
& DSO & $99.70 \pm 0.00$ & $61.03 \pm 0.75$ & $13.79 \pm 0.25$ & $28.99 \pm 0.55$ \\
& \tft (mesh) & $\mathbf{99.71 \pm 0.02}$ & $64.86 \pm 0.91$ & $10.97 \pm 0.19$ & $23.93 \pm 0.55$ \\
& \tft (token) & $\mathbf{99.71 \pm 0.19}$ & $\mathbf{65.08 \pm 1.18}$ & $\mathbf{7.98 \pm 1.12}$ & $\mathbf{18.96 \pm 2.07}$ \\
\midrule

\multirow{4}{*}{Toys4K}
& TRELLIS.2 & 98.20 & 46.80 & 21.90 & 41.34 \\
& DSO & $98.78 \pm 0.17$ & $48.76 \pm 0.39$ & $18.90 \pm 0.33$ & $39.64 \pm 0.40$ \\
& \tft (mesh) & $98.87 \pm 0.17$ & $54.09 \pm 0.95$ & $16.59 \pm 0.32$ & $35.26 \pm 0.58$ \\
& \tft (token) & $\mathbf{99.40 \pm 0.34}$ & $\mathbf{59.01 \pm 1.48}$ & $\mathbf{11.83 \pm 1.91}$ & $\mathbf{29.12 \pm 2.97}$ \\
\bottomrule
\end{tabular}
\end{table*}

\subsection{QEM Reliability over All Attempted Samples}
\label{app:qem_reliability}

The QEM target-reaching rates in Tables~\ref{tab:downstream}
and~\ref{tab:qem} are computed over completed QEM runs yielding
valid simplified meshes.
Here, we additionally assess end-to-end reliability over all attempted
evaluation samples, including those that do not produce a valid mesh
or simplified output.

For each dataset and evaluation run, we define
\[
R_{\mathrm{all}}
=
\frac{N_{\mathrm{target}}}{N_{\mathrm{attempted}}},
\]
where $N_{\mathrm{attempted}}$ is the total number of attempted
evaluation samples, and $N_{\mathrm{target}}$ is the number producing
valid simplified meshes with
$F_{\mathrm{final}}\leq F_{\mathrm{target}}$.
Missing or invalid outputs and simplification failures remain in the
denominator and contribute zero to the numerator.
A valid simplified mesh exceeding the target face count is counted
as a target miss, rather than an execution failure.

Pretrained TRELLIS.2 and TopoFT (token) have the same overall pipeline
failure rate of $0.08\%$.
All recorded failures occur when the shared frozen Stage-1 model
generates an empty set of active voxels.
In these cases, no mesh is generated, and Stage-2 generation and
QEM simplification are skipped.
These failures therefore occur before the fine-tuned Stage-2 flow model
is invoked.

\begin{table}[t]
\centering
\small
\setlength{\tabcolsep}{6pt}
\renewcommand{\arraystretch}{1.08}
\caption{
\textbf{QEM target-reaching rates over all attempted samples.}
Missing or invalid outputs and execution failures are counted as
unsuccessful outcomes.
The target face count follows App.~\ref{app:qem_details}.
}
\label{tab:qem_all_attempts}
\begin{tabular}{llc}
\toprule
Dataset & Method & Target reached (\%) $\uparrow$ \\
\midrule
GSO
    & TRELLIS.2 & 73.90 \\
    & TopoFT    & \textbf{98.83} \\
\midrule
Fusion 360
    & TRELLIS.2 & 90.81 \\
    & TopoFT    & \textbf{99.25} \\
\midrule
OmniObject3D
    & TRELLIS.2 & 52.66 \\
    & TopoFT    & \textbf{99.30} \\
\midrule
Toys4K
    & TRELLIS.2 & 62.09 \\
    & TopoFT    & \textbf{95.75} \\
\bottomrule
\end{tabular}
\end{table}

As shown in Table~\ref{tab:qem_all_attempts}, TopoFT achieves
higher target-reaching rates across all four datasets when
all attempted samples are included.
\subsection{Qualitative Comparisons}
\label{app:qualitative}

\begin{figure}[t]
    \centering
    \includegraphics[width=\textwidth]{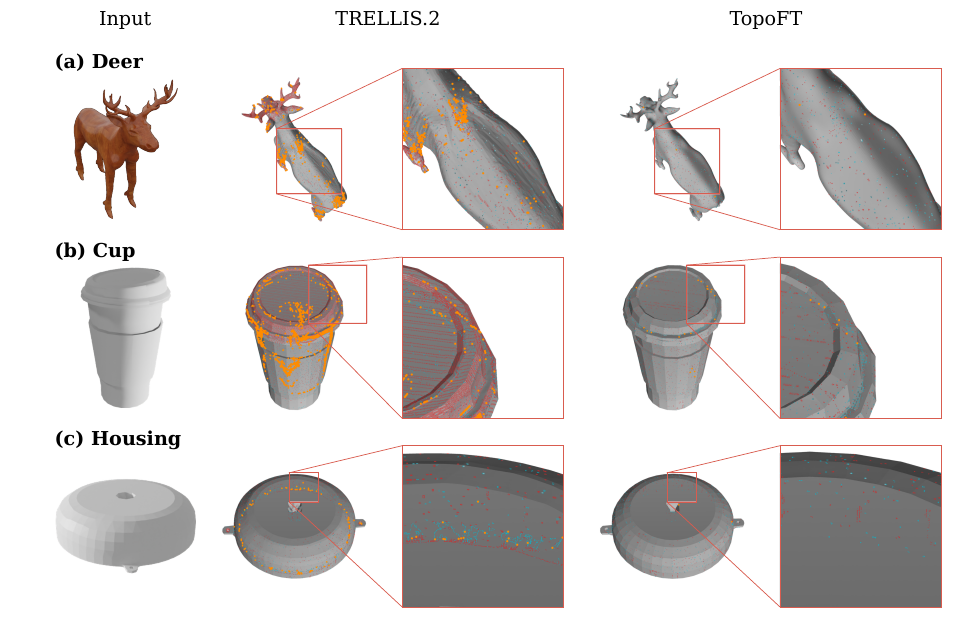}
    \caption{
    \textbf{Qualitative comparison of mesh topology.}
    Non-manifold edges (NME) are drawn as red line segments and boundary edges (BND) as cyan line segments along their projected mesh edges.
    Non-manifold vertices (NMV) are shown as orange dots at their projected vertex positions.
    Light-red boxes and connectors indicate the regions shown in the enlarged views.
    TopoFT substantially reduces localized topology irregularities.
    }
    \label{fig:qualitative_topology}
\end{figure}

\begin{figure}[t]
    \centering
    \includegraphics[
        width=\textwidth,
        height=0.82\textheight,
        keepaspectratio
    ]{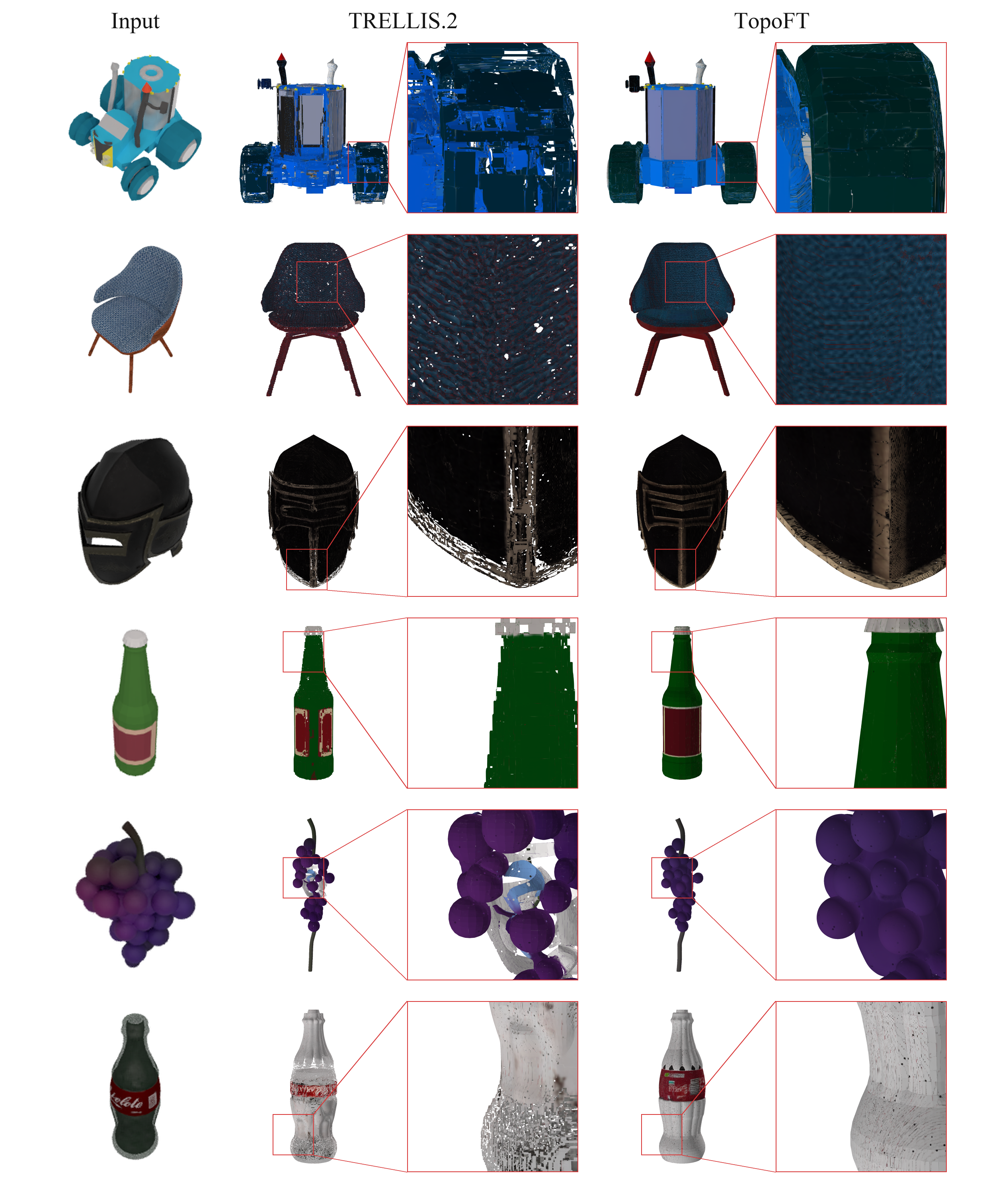}
    \caption{
        \textbf{Simple objects (I).} Enlarged comparisons of TRELLIS.2 and TopoFT. The zoomed-in regions show fewer visible gaps and cleaner local surfaces in TopoFT results.
    }
    \label{fig:qualitative_appearance1}
\end{figure}

\begin{figure}[t]
    \centering
    \includegraphics[
        width=\textwidth,
        height=0.82\textheight,
        keepaspectratio
    ]{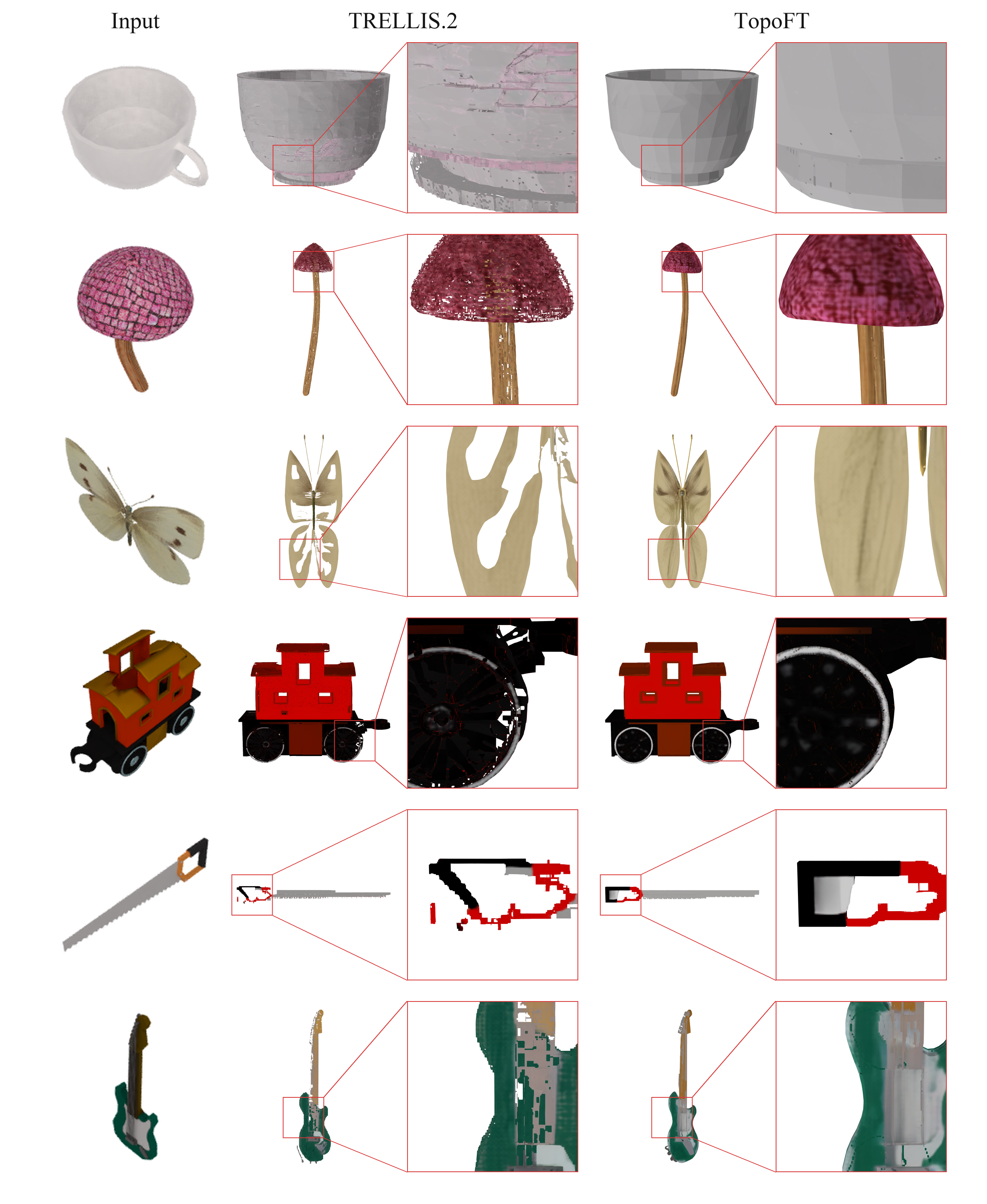}
    \caption{
    \textbf{Simple objects (II).}
Enlarged comparisons of TRELLIS.2 and TopoFT. TopoFT produces smoother and more complete surfaces across different object shapes.
    }
    \label{fig:qualitative_appearance2}
\end{figure}

\begin{figure}[t]
    \centering
    \includegraphics[
        width=\textwidth,
        height=0.82\textheight,
        keepaspectratio
    ]{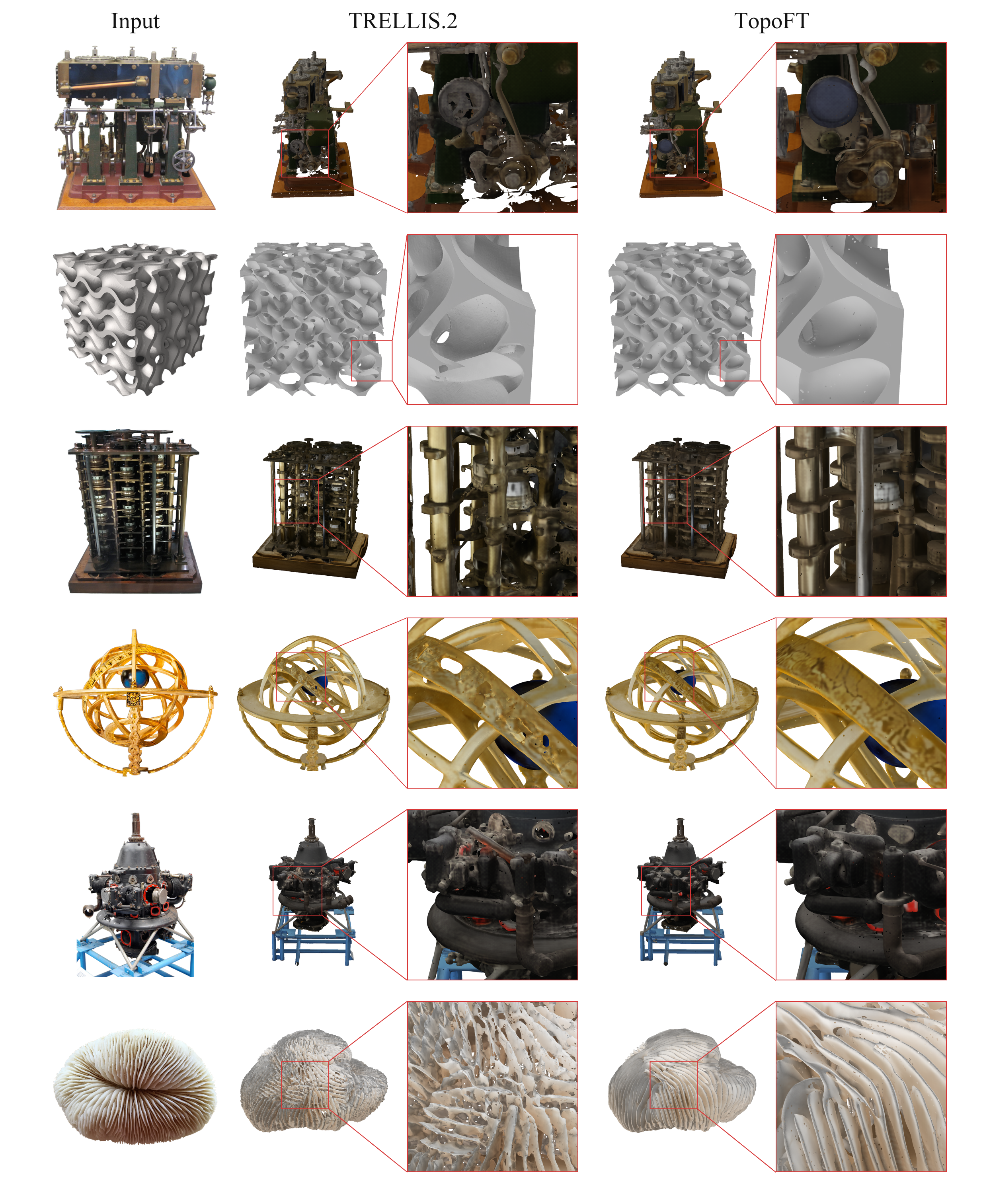}
    \caption{
    \textbf{Complex objects (I).}
 Enlarged comparisons of TRELLIS.2 and TopoFT. The zoomed-in regions show reduced surface artifacts in complex mechanical and detailed structures. Some irregularities remain in complex shapes.
    }
    \label{fig:qualitative_appearance3}
\end{figure}

\begin{figure}[t]
    \centering
    \includegraphics[
        width=\textwidth,
        height=0.82\textheight,
        keepaspectratio
    ]{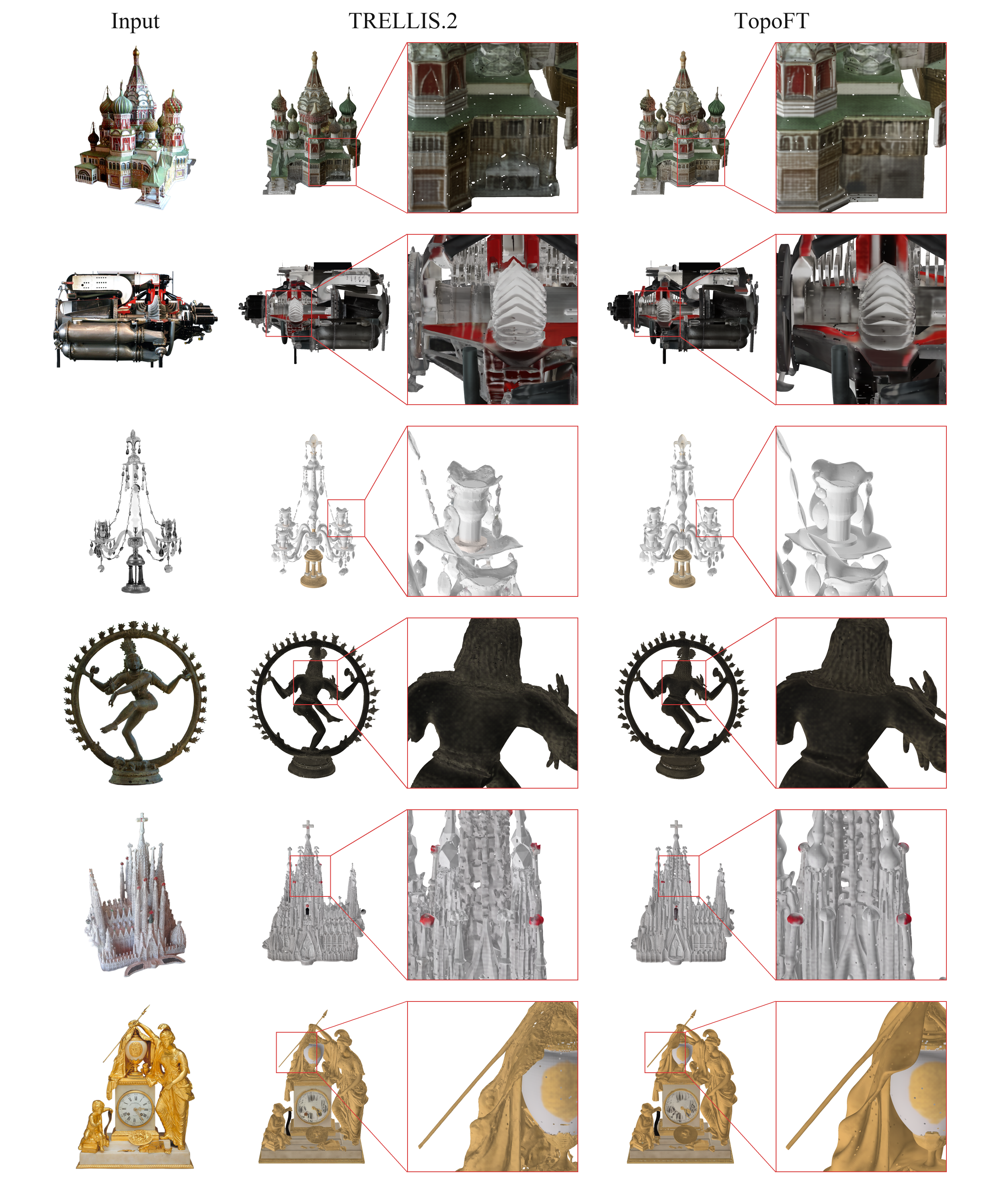}
    \caption{
    \textbf{Complex objects (II).}
 Enlarged comparisons of TRELLIS.2 and TopoFT. The zoomed-in regions show smoother and more regular local surfaces in several TopoFT results. Some irregularities remain in complex shapes.
    }
    \label{fig:qualitative_appearance4}
\end{figure}

Figures~\ref{fig:qualitative_topology} and
\ref{fig:qualitative_appearance1}--\ref{fig:qualitative_appearance4}
provide complementary qualitative comparisons between
pretrained TRELLIS.2 and TopoFT.

\paragraph{Topology visualization.}
Both methods use the same viewing configurations and deterministic marker-selection procedure.
For legibility, candidates of each defect type are sorted by their mesh edge or vertex indices and selected at evenly spaced indices in the sorted sequence when subsampling is needed.

\subsection{Sensitivity to Topology-Objective Weights}
\label{app:weight_sensitivity}

We examine the sensitivity of TopoFT to the relative weights
$(w_1,w_2,w_3)$ of the three topology terms on GSO.
We evaluate four weight configurations using a fixed training seed while
keeping all other training and evaluation settings unchanged.
As shown in Table~\ref{tab:weight_sensitivity}, TopoFT achieves low topology
irregularity across all tested configurations, while the exact NME, NMV,
and BND values depend on the relative weighting.
In particular, $(0.4,0.2,0.4)$ yields the lowest values for all three metrics
in this study, whereas NMV shows relatively larger variation across
configurations due to its small absolute magnitude.
\textbf{For the main experiments, we use the fixed configuration
$(0.3,0.2,0.5)$ across all datasets rather than tuning the weights for each
benchmark}.
Overall, the results indicate that the topology-objective weights affect the
resulting topology profile, while TopoFT remains effective across the tested
configurations.

\begin{table}[ht]
\centering
\small
\setlength{\tabcolsep}{6pt}
\renewcommand{\arraystretch}{1.05}
\caption{
\textbf{Sensitivity to topology-objective weights.}
We vary $(w_1,w_2,w_3)$ while keeping all other settings fixed.
The configuration used in the main experiments is marked by $\dagger$.
}
\label{tab:weight_sensitivity}
\begin{tabular}{@{}lccc@{}}
\toprule
$(w_1,w_2,w_3)$
& NME (\textperthousand) $\downarrow$
& NMV (\textperthousand) $\downarrow$
& BND (\textperthousand) $\downarrow$ \\
\midrule
$(1/3,1/3,1/3)$
& 3.82 & 0.16 & 6.46 \\
$(0.3,0.3,0.4)$
& 4.32 & 0.22 & 6.34 \\
$(0.4,0.2,0.4)$
& \textbf{3.43} & \textbf{0.07} & \textbf{5.25} \\
$(0.3,0.2,0.5)^{\dagger}$
& 3.99 & 0.17 & 5.80 \\
\bottomrule
\end{tabular}
\end{table}

\section{Additional Experimental Details}
\label{app:experimental_details}

This appendix provides supplementary details for the topology diagnostic study, training configuration, baseline construction, validation procedure, and evaluation protocols used in our experiments.

\subsection{Topology Diagnostic Protocol}
\label{app:topology_diagnosis}

We provide additional details for the controlled diagnostic study in Sec.~\ref{sec:topology_diagnosis}.
The study uses 5,000 topology-regular meshes from the Fusion 360 Gallery Segmentation Dataset and progressively introduces components of the pretrained TRELLIS.2 geometry pipeline.
No hole filling, vertex welding, remeshing, mesh repair, or connected-component filtering is applied before evaluation.

\paragraph{Diagnostic set.}
We select 5,000 triangular meshes from the official Fusion 360 training split that satisfy strict mesh-validity checks and contain no non-manifold edges, non-manifold vertices, or boundary edges.

\paragraph{Diagnostic pipelines.}
Following Fig.~\ref{fig:topology_diagnosis}, we evaluate four progressively more complete pipelines with O-Voxel decoding and mesh extraction at resolution \(512\).

Pipeline A performs a direct O-Voxel round trip by converting each source mesh to O-Voxel and extracting it back to a mesh.
Pipeline B additionally performs an SC-VAE encode--decode reconstruction of the O-Voxel representation.
The SC-VAE encoder is used only for this diagnostic reconstruction and is not part of the forward generation pipeline.
The comparison between Pipelines A and B therefore measures the additional topology irregularity introduced by SC-VAE reconstruction.

Pipeline C introduces Stage-2 shape-SLat generation while retaining an oracle spatial structure derived from the paired source mesh.
The active spatial locations \(\gS\) are obtained from the source mesh, while the Stage-2 flow model generates the corresponding shape-SLat tokens \(x_0\).
Pipelines B and C therefore use spatial locations derived from the same source mesh but differ in how the shape-SLat tokens are obtained.
Their difference isolates the topology change associated with Stage-2 shape-SLat generation without introducing Stage-1 prediction errors.

Pipeline D corresponds to full pretrained TRELLIS.2 generation.
It replaces the oracle spatial structure in Pipeline C with the structure predicted by Stage-1.
The comparison between Pipelines C and D therefore measures the additional topology change associated with Stage-1 structure prediction.

\paragraph{Complete diagnostic results.}

\begin{table*}[t]
\centering
\small
\setlength{\tabcolsep}{6pt}
\renewcommand{\arraystretch}{1.05}
\caption{\textbf{Stage-wise topology diagnosis on 5,000 topology-regular Fusion 360 meshes.}
Pipelines A--D correspond to the four diagnostic pipelines in Fig.~\ref{fig:topology_diagnosis}.
``Irregular meshes'' denotes the fraction of outputs containing at least one NME, NMV, or BND.
The three rightmost columns report the mean per-mesh topology ratios defined in Sec.~\ref{sec:preliminaries}.
}
\label{tab:topology_diagnostic_results}
\resizebox{\textwidth}{!}{%
\begin{tabular}{llrrrr}
\toprule
Pipeline
& Configuration
& \multicolumn{1}{c}{Irregular meshes (\textperthousand)}
& \multicolumn{1}{c}{$\overline{\rho}_{\nme}$ (\textperthousand)}
& \multicolumn{1}{c}{$\overline{\rho}_{\nmv}$ (\textperthousand)}
& \multicolumn{1}{c}{$\overline{\rho}_{\bnd}$ (\textperthousand)} \\
\midrule
A & O-Voxel meshing                 & 518.8 & 0.220 & 0.002 & 0.381 \\
B & SC-VAE reconstruction           & 616.0 & 0.256 & 0.003 & 0.380 \\
C & Stage-2 shape-SLat generation   & 907.0 & 6.104 & 0.133 & 4.740 \\
D & Full TRELLIS.2         & 933.6 & 8.111 & 0.215 & 7.712 \\
\bottomrule
\end{tabular}
}
\end{table*}

The complete results confirm the trend shown in Fig.~\ref{fig:topology_diagnosis}.
O-Voxel meshing already introduces topology irregularity into some topology-regular inputs, while SC-VAE reconstruction causes only small changes in the mean irregularity ratios.
The largest increase occurs when Stage-2-generated shape-SLat tokens are introduced.
The mean $\rho_{\nme}$, $\rho_{\nmv}$, and $\rho_{\bnd}$ increase by approximately $23.8\times$, $44.3\times$, and $12.5\times$, while the fraction of irregular meshes increases from $61.60\%$ to $90.70\%$.
Replacing the oracle spatial structure with the Stage-1 prediction further increases the irregular-mesh rate to $93.36\%$.
This additional increase is substantially smaller than that associated with Stage-2 shape-SLat generation.

\subsection{Training and Validation Details}
\label{app:training_configuration}

\paragraph{Data and preprocessing.}
\label{app:data_partitions}

The training and validation partitions follow Sec.~\ref{sec:experimental_setup}.
The 30,000 training images form the available conditioning pool from which conditioning views are selected during post-training.
All rendered conditioning images are processed using the TRELLIS.2 training preprocessing pipeline and fixed before post-training.
No random image augmentation is applied.

For each conditioning view, the frozen Stage-1 model is evaluated once before post-training and the resulting sparse structure is cached.
The same cached structure is reused throughout training and validation.
This isolates Stage-2 optimization from variations in Stage-1 sampling.

\paragraph{Training configuration.}

Table~\ref{tab:training_config} summarizes the optimization settings used by the learned methods.

\begin{table}[t]
\centering
\small
\setlength{\tabcolsep}{5pt}
\renewcommand{\arraystretch}{1.08}
\caption{
Training configuration used for the learned methods unless otherwise specified.
}
\label{tab:training_config}

\begin{tabular}{ll}
\toprule
Setting & Value \\
\midrule
Stage-2 samples per conditioning visit & \(K=8\) \\
Stage-2 sampling steps & 12 \\
CFG strength & 7.5 \\
CFG rescale & 0.5 \\
 \(w_1,w_2,w_3,w_4\) & \(0.3,0.2,0.5,0.1\) \\
Fine-tuned module & Stage-2 flow model \\
Frozen modules & Image encoder, Stage-1, SC-VAE decoder \\
LoRA rank & 64 \\
LoRA \(\alpha\) & 128 \\
LoRA dropout & 0 \\
Optimizer & AdamW \\
Learning rate & \(1\times10^{-5}\) \\
Weight decay & 0.01 \\
Effective training batch size & 24 \\
Optimizer steps per online round & 10 \\
Validation interval & 100 updates \\
Training seeds & 42, 123, 2027 \\
Maximum optimizer updates & 3,500 \\
\bottomrule
\end{tabular}
\end{table}

\paragraph{Stage-2 sampling.}

For each selected conditioning image, TopoFT generates \(K=8\) shape-SLat samples from the current Stage-2 flow model.
The samples share the same conditioning representation and cached Stage-1 sparse structure but use independent Stage-2 sampling noise.
We use the \texttt{FlowEulerGuidanceIntervalSampler} with 12 sampling steps.
Classifier-free guidance uses a strength of \(7.5\) and a guidance rescale of \(0.5\).

\paragraph{The \texttt{logit-normal} distribution $p(t)$ of flow-matching timesteps.}

For each generated sample, the flow-matching timestep is independently sampled as
\begin{equation}
z\sim\mathcal{N}(0,1),
\qquad
t=\operatorname{sigmoid}(1+z),
\end{equation}
corresponding to a \texttt{logit-normal} distribution~\citep{trellis2025} with location parameter \(1\) and scale parameter \(1\).
The sampled timestep is used to construct the noisy state and target velocity in Sec.~\ref{sec:dual_branch}.

\paragraph{Optimization.}

The effective training batch size of 24 counts generated Stage-2 shape-SLat samples rather than conditioning images or individual tokens.
With $K=8$ samples per conditioning visit, one effective batch therefore contains samples from three conditioning-image visits.
We optimize the LoRA parameters using AdamW with learning rate \(1\times10^{-5}\) and weight decay \(0.01\).
LoRA uses rank \(64\), scaling parameter \(\alpha=128\), and zero dropout.
LoRA is applied to the self-attention and cross-attention projection layers in all Transformer blocks of the Stage-2 flow model, while the remaining parameters are kept frozen.
\paragraph{Online optimization schedule.}

At the beginning of each online round, the current Stage-2 flow model is frozen as the sampling model for that round.
The collected samples are partitioned into mini-batches and each sample is used once for optimization.
Each online round performs 10 optimizer updates before the sampling model is refreshed.

\paragraph{Reference meshes.}
\label{app:complexity_references}

For each conditioning view used during training or validation, we generate one fixed reference mesh using the frozen pretrained TRELLIS.2 model.
The reference mesh is generated using the same conditioning image and cached Stage-1 sparse structure as the corresponding training sample.
The reference meshes are fixed before post-training and shared by TopoFT, DSO, all training seeds, and the corresponding ablations.
The reference mesh statistics and mesh-to-token cost decomposition follow the definitions in the main method section.

\paragraph{Degenerate decoded meshes.}
\label{app:degenerate_meshes}
A decoded mesh is treated as empty when it contains no triangular faces,
including both meshes with no vertices and meshes containing vertices but no faces.
For such outputs, the normalized NME, NMV, and BND ratios are undefined;
we therefore assign the maximal penalty to each topology term.
Since an empty mesh has no edges, its complexity-preserving penalty equals $w_4$, giving
\begin{equation}
D(\mathcal{M}_{\mathrm{empty}})
=
w_1+w_2+w_3+w_4
=
1.1.
\end{equation}
Empty outputs are retained in the $K$-sample candidate group rather than discarded.
Their cost is distributed over the token support of the cached reference mesh such that
the token cost contributions preserve the corresponding mesh-level cost, after which
the same mesh-level group-relative advantage computation is applied as for non-empty candidates.

\paragraph{Validation and checkpoint selection.}
\label{app:validation_protocol}

For each object in the validation set, we generate one sample using a fixed conditioning image, cached Stage-1 sparse structure, and Stage-2 generation seed shared across methods, training runs, and checkpoints.
The regularized topology cost is computed for each sample and averaged over the validation set.
All learned methods are evaluated at the same optimizer-update intervals.
For each training run, we select the checkpoint with the lowest mean validation cost within 3,500 optimizer updates.

\subsection{Training Runtime and Online Feedback Overhead}
\label{app:training_cost}

A complete TopoFT training run, including validation, takes
22.97 hours of wall-clock time on two NVIDIA RTX PRO 6000
Blackwell GPUs, corresponding to approximately 45.94 GPU-hours.
Topology evaluation uses 24 CPU workers on two Intel Xeon
Platinum 8470Q processors, with 12 workers assigned to each
GPU rank.
Table~\ref{tab:training_runtime} reports the breakdown of total
wall-clock time.

\begin{table}[t]
\centering
\small
\setlength{\tabcolsep}{4pt}
\renewcommand{\arraystretch}{1.08}
\caption{
\textbf{Training runtime breakdown.}
We report total wall-clock time and the percentage attributable
to each component, including validation.
Topology evaluation includes only the exposed waiting time
after asynchronous execution.
Rounded component times and percentages may not sum exactly
to the reported totals.
}
\label{tab:training_runtime}
\begin{tabular}{@{}lrr@{}}
\toprule
Component & Total (h) & Share (\%) \\
\midrule
Stage-2 sampling                    & 13.13 & 57.2 \\
Mesh decoding                       & 0.60  & 2.6  \\
Topology evaluation (exposed wait)   & 1.47  & 6.4  \\
Optimization                        & 3.44  & 15.0 \\
Validation                          & 1.32  & 5.8  \\
Other overhead                      & 3.00  & 13.1 \\
\midrule
\textbf{Total} & \textbf{22.97} & \textbf{100.0} \\
\bottomrule
\end{tabular}
\end{table}

\textbf{Asynchronous topology evaluation.}
Mesh topology evaluation runs asynchronously on CPU workers,
overlapping with GPU sampling and decoding.
Some evaluations extend beyond the overlapping GPU computation,
resulting in additional waiting time.
The topology-evaluation entry in
Table~\ref{tab:training_runtime} records this exposed waiting
time rather than the full CPU evaluation time.
All topology costs are collected before the corresponding
optimization update, ensuring that each update uses feedback
from its current samples.
Other overhead includes inter-process communication,
synchronization, data loading, and logging.

\textbf{Cost of online feedback.}
Stage-2 sampling accounts for 57.2\% of total wall-clock time
and is the dominant computational cost.
Mesh decoding and exposed topology-evaluation waiting together
account for 2.07 hours, or approximately 9.0\% of the complete
training runtime, including validation.

\subsection{DSO Baseline Construction}
\label{app:dso_details}

We adapt the direct reward optimization formulation of DSO~\citep{dso2025} to topology feedback.
Unlike TopoFT, which continually regenerates samples from the evolving Stage-2 flow model, DSO trains on an offline dataset generated once from the frozen pretrained TRELLIS.2 model.
For each selected conditioning image, the pretrained Stage-2 flow model generates \(K=8\) shape-SLat samples, which are decoded and evaluated using the same regularized topology cost and per-view reference meshes as TopoFT.
The resulting offline corpus contains 84,000 Stage-2 samples, corresponding exactly to 3,500 optimizer updates with an effective batch size of 24.
Each sample is used once during training, with no sample reuse.

The topology cost is continuous, whereas DSO assumes a binary reward signal.
We therefore convert the topology cost into a binary reward using a global threshold over the offline training dataset.
Let \(D^{(i)}\) denote the regularized topology cost of offline sample \(i\).
For each DSO run, we define
\begin{equation}
\tau_{\mathrm{DSO}}
=
\operatorname{median}_{i\in\mathcal{D}_{\mathrm{offline}}}
D^{(i)},
\end{equation}
and assign
\begin{equation}
r^{(i)}
=
\begin{cases}
1, & D^{(i)} \leq \tau_{\mathrm{DSO}},\\
0, & D^{(i)} > \tau_{\mathrm{DSO}}.
\end{cases}
\end{equation}

The threshold is computed only from the offline training dataset.
Using a dataset-level threshold provides a common topology-quality criterion across conditioning inputs rather than imposing a separate ranking within each sample group.

Following the DRO objective of DSO~\citep{dso2025}, the binary reward determines the sign of the flow-matching objective:
\begin{equation}
\mathcal{L}_{\mathrm{DSO}}
=
\frac{1}{N}
\sum_{j=1}^{N}
\left(2r^{(i)}-1\right)
\left\|
v_{\theta,j}^{(i)}
-
v_{j}^{\star,(i)}
\right\|_2^2
.
\end{equation}

Here, \(t\) denotes the sampled flow-matching timestep, and the dependence of \(v_{\theta,j}^{(i)}\) on \(t\) through the interpolated state \(x_t^{(i)}\) is omitted for notational simplicity.
All remaining optimization settings follow Table~\ref{tab:training_config}.
For the multi-seed evaluation, each DSO run independently generates its offline dataset using the corresponding random seed and therefore differs in both offline sample generation and optimization randomness.

\subsection{Evaluation Protocols}
\label{app:evaluation_protocols}

\subsubsection{Geometric Fidelity}
\label{app:geometry_evaluation}

We evaluate geometric fidelity on GSO, Fusion 360, OmniObject3D, and Toys4K.
For each generated mesh, we sample surface points by area to match the number of points in the corresponding ground-truth point cloud.
This results in 16,384 prediction points for GSO, Fusion 360, and OmniObject3D, and 10,000 points for Toys4K.

For GSO, the ground-truth point clouds are obtained by offline surface sampling from the official meshes.
For Fusion 360, we use offline surface samples from the official s2.0.1 test meshes stored in a validated cache.
For OmniObject3D, we directly use the official 16,384-point PLY files.
For Toys4K, we directly use the provided 10,000-point NPZ point clouds without resampling.

Before distance computation, we apply RMS-based scale normalization
to the predicted and ground-truth point sets.
We then align each prediction to its ground truth using FPFH-based
global registration with RANSAC, followed by rigid ICP refinement.
These transformations are applied only during evaluation;
the model weights and generated meshes remain unchanged.

Let \(P\) denote the normalized and rigidly aligned prediction point
set and \(Q\) the normalized ground-truth point set.

We define the directional nearest-neighbor distances as
\begin{equation}
d_{P\rightarrow Q}(p)
=
\min_{q\in Q}\|p-q\|_2,
\qquad
d_{Q\rightarrow P}(q)
=
\min_{p\in P}\|q-p\|_2.
\end{equation}

The symmetric squared Chamfer distance is
\begin{equation}
\operatorname{CD}(P,Q)
=
\frac{1}{|P|}
\sum_{p\in P}
d_{P\rightarrow Q}(p)^2
+
\frac{1}{|Q|}
\sum_{q\in Q}
d_{Q\rightarrow P}(q)^2.
\label{eq:app_chamfer}
\end{equation}

To characterize larger surface deviations, we report a bidirectional P95 defined as the larger of the two directional 95th-percentile distances:
\begin{equation}
\operatorname{P95}(P,Q)
=
\max\left(
\operatorname{Quantile}_{0.95}
\left(\{d_{P\rightarrow Q}(p)\}_{p\in P}\right),
\operatorname{Quantile}_{0.95}
\left(\{d_{Q\rightarrow P}(q)\}_{q\in Q}\right)
\right).
\label{eq:app_p95}
\end{equation}

For a distance threshold \(\tau\), precision and recall are defined as
\begin{equation}
\operatorname{Prec}_{\tau}(P,Q)
=
\frac{1}{|P|}
\sum_{p\in P}
\mathbb{I}
\left[
d_{P\rightarrow Q}(p)\leq\tau
\right],
\end{equation}
and
\begin{equation}
\operatorname{Rec}_{\tau}(P,Q)
=
\frac{1}{|Q|}
\sum_{q\in Q}
\mathbb{I}
\left[
d_{Q\rightarrow P}(q)\leq\tau
\right].
\end{equation}

The corresponding F-score is
\begin{equation}
F_{\tau}
=
\frac{
2\,\operatorname{Prec}_{\tau}\operatorname{Rec}_{\tau}
}{
\operatorname{Prec}_{\tau}+\operatorname{Rec}_{\tau}
},
\label{eq:app_fscore}
\end{equation}
with \(F_{\tau}=0\) when both precision and recall are zero.

We evaluate F-score at
\(\tau\in\{0.005,0.01,0.02,0.05\}\).
These thresholds are expressed in RMS-normalized coordinates
and do not correspond to physical units.

Surface sampling is deterministic under the prescribed evaluation seed.
For a given benchmark object, the same prediction-sampling seed is used across methods and training seeds, ensuring paired geometric evaluation.

Metrics are first computed independently for each object and then averaged over objects for which the corresponding metric is finite and successfully computed.
For learned methods, we first compute one benchmark mean for each training seed in \(\{42,123,2027\}\), and report the mean and sample standard deviation across these three runs.

Mesh-complexity statistics are computed separately on the original raw indexed meshes used for topology evaluation, without vertex welding, remeshing, simplification, or topology repair.
\subsubsection{Downstream Mesh Processing}
\label{app:downstream_evaluation}

All downstream experiments operate directly on the generated meshes without topology repair.
All compared methods use identical downstream configurations.

\paragraph{QEM simplification.}
\label{app:qem_details}

We simplify each raw indexed mesh independently using PyMeshLab 2025.7.post1 with quadric edge-collapse simplification.
For an input mesh with \(F\) faces, the requested target face count is
\begin{equation}
F_{\mathrm{target}}
=
\max\left(1,\left\lceil 0.1F \right\rceil\right).
\end{equation}

Boundary preservation and topology preservation are enabled, and optimal vertex placement is used.
The same simplification configuration is applied to all methods.

A sample is considered to reach the requested simplification target when
\begin{equation}
F_{\mathrm{final}}
\leq
F_{\mathrm{target}}.
\end{equation}

The target-reaching rates in Tables~\ref{tab:downstream}
and~\ref{tab:qem} are computed over completed QEM runs yielding
valid simplified meshes.
The final-to-original face-count ratio $F_{\mathrm{final}}/F$
is averaged over the same set of outputs.
Values closer to $10\%$ indicate that the requested simplification
level is more closely achieved.

Reliability over all attempted evaluation samples, including
generation and simplification failures, is reported in
App.~\ref{app:qem_reliability}.

\paragraph{Cura slicing.}
\label{app:cura_details}

We slice meshes using CuraEngine 5.13.0 with a fixed Creality Ender-3 machine profile shared by all methods.
To isolate generator-side topology from slicer-side correction, we disable CuraEngine operations that modify or repair mesh connectivity.
All remaining slicing settings are kept identical across methods.
The layer height is fixed to $0.2\,\mathrm{mm}$, with the initial layer height also set to $0.2\,\mathrm{mm}$.
Each mesh is uniformly scaled such that its longest axis-aligned bounding-box extent is \(80\,\mathrm{mm}\).
The scaled mesh is centered on the build plate and translated along the \(z\) axis such that its minimum \(z\) coordinate is zero.
The original orientation is preserved, with no rotation or automatic reorientation.

\paragraph{Open-wall detection.}

For each non-empty slicing layer, we inspect the endpoints of the generated contour paths.
Two endpoints are treated as connected when their Euclidean separation does not exceed
\begin{equation}
\tau_{\mathrm{gap}}
=
0.1\,\mathrm{mm}.
\end{equation}

Endpoints that remain unmatched under this threshold are classified as open-wall endpoints.
A contour path containing at least one open-wall endpoint is classified as an open-wall path.
A layer containing at least one such path is classified as an affected layer.

\paragraph{Evaluation metrics.}

A mesh is considered to produce a valid toolpath when CuraEngine completes slicing successfully and generates a non-empty model toolpath.
The valid-toolpath rate is the fraction of evaluated meshes satisfying this condition.
The open-contour-free rate (OCF) is the fraction of meshes with valid toolpaths for which no open-wall path is detected.

The open-wall ratio (OWR) is
\begin{equation}
\mathrm{OWR}
=
\frac{N_{\mathrm{open\text{-}wall\ paths}}}
{N_{\mathrm{contour\ paths}}},
\end{equation}
and the affected-layer ratio (AL) is
\begin{equation}
\mathrm{AL}
=
\frac{N_{\mathrm{affected\ layers}}}
{N_{\mathrm{nonempty\ layers}}}.
\end{equation}

Both OWR and AL are computed per mesh over meshes with valid, non-empty model toolpaths and then averaged within each benchmark, so that each included mesh contributes equally to the reported metric.
All downstream metrics are computed separately for each benchmark under the same evaluation protocol.
For DSO and both TopoFT variants, results are reported as the mean and standard deviation over three independently trained seeds.

\section{Proof of Proposition~\ref{prop:topoft_properties}}
\label{app:proof}

\paragraph{Property (i): Exact global-to-local preservation.}
Let $\mathcal{M}^{(i)}=\mathrm{Dec}(x_0^{(i)})$ denote the decoded mesh of
sample $i$, with vertex and edge sets $\mathcal{V}^{(i)}$ and
$\mathcal{E}^{(i)}$.
From Eq.~\ref{eq:token_count},
\[
\sum_j C_j(\mathcal{V}')=|\mathcal{V}'|,
\qquad
\sum_j C_j(\mathcal{E}')=|\mathcal{E}'|.
\]
Therefore, summing Eq.~\ref{eq:token_cost_contribution} over all tokens gives
\[
\begin{aligned}
\sum_j q_j^{(i)}
={}&
w_1\rho_{\nme}(\mathcal{M}^{(i)})
+
w_2\rho_{\nmv}(\mathcal{M}^{(i)})
+
w_3\rho_{\bnd}(\mathcal{M}^{(i)}) \\
&+
w_4 s^{(i)}
\frac{
|\mathcal{E}^{\mathrm{ref}}|-|\mathcal{E}^{(i)}|
}{
|\mathcal{E}^{\mathrm{ref}}|
}.
\end{aligned}
\]
Since
\[
s^{(i)}
=
\operatorname{sign}
\left(
|\mathcal{E}^{\mathrm{ref}}|-|\mathcal{E}^{(i)}|
\right)
\]
and $\operatorname{sign}(x)x=|x|$, the last term becomes
\[
w_4
\left|
1-\frac{|\mathcal{E}^{(i)}|}
{|\mathcal{E}^{\mathrm{ref}}|}
\right|.
\]
Hence,
\[
\sum_j q_j^{(i)}=D^{(i)}.
\]

Moreover,
\[
\sum_j \bar q_j
=
\frac{1}{K}\sum_{k=1}^{K}\sum_j q_j^{(k)}
=
\frac{1}{K}\sum_{k=1}^{K}D^{(k)}
=
\bar D.
\]
Therefore,
\[
\sum_j a_j^{(i)}
=
\frac{
\sum_j\bar q_j-\sum_jq_j^{(i)}
}{
\sigma_D+\zeta
}
=
\frac{\bar D-D^{(i)}}{\sigma_D+\zeta}
=
A^{(i)}.
\]

\paragraph{Property (ii): Anchored signed-gradient preservation.}
For $a_j^{(i)}<0$, the negative-branch loss is
\[
\ell_j^{(i)}
=
\|v_{\theta,j}^{(i)}-v_{\mathrm{neg},j}^{(i)}\|_2^2,
\]
which is non-negative and is minimized at
$v_{\theta,j}^{(i)}=v_{\mathrm{neg},j}^{(i)}$.
We treat $a_j^{(i)}$, $v_{\mathrm{old},j}^{(i)}$, and
$v_j^{\star,(i)}$ as constants when differentiating with respect to
$v_{\theta,j}^{(i)}$.
At the sampling-model anchor,
\[
\begin{aligned}
\left.
\nabla_{v_{\theta,j}^{(i)}}\ell_j^{(i)}
\right|_{v_{\theta,j}^{(i)}=v_{\mathrm{old},j}^{(i)}}
&=
2
\left(
v_{\mathrm{old},j}^{(i)}
-
v_{\mathrm{neg},j}^{(i)}
\right) \\
&=
2a_j^{(i)}
\left(
v_{\mathrm{old},j}^{(i)}
-
v_j^{\star,(i)}
\right),
\end{aligned}
\]
where the second equality follows from
Eq.~\ref{eq:negative_target}.
For $a_j^{(i)}\geq0$, differentiating the positive branch directly gives
the same expression.
Hence, for either branch, the local gradient at the anchor equals that of
the formal signed flow-matching objective.

\section{Implementation Details for Algorithm~\ref{alg:online_ft}}

For notation in Alg.~\ref{alg:online_ft_details}, $i$ indexes the $K$
candidates generated under the same condition during sample collection.
After the collected samples are pooled and partitioned into mini-batches,
$b$ indexes an individual sample in the current mini-batch
$\mathcal{B}_m$; hence its token count
$N^{(b)}=|\mathcal{S}^{(b)}|$ may vary across samples.
\begin{algorithm}[t]
\caption{Detailed Topology-Aware Online Post-Training (TopoFT)}
\label{alg:online_ft_details}
\small
\begin{algorithmic}[1]

\Require Pretrained Stage-2 flow model parameters $\theta_{\mathrm{ref}}$;
frozen Stage-1 model;
fixed Stage-3 decoding and meshing pipeline $\mathrm{Dec}$;
conditioning dataset $\mathcal{C}$;
cached reference pairs
$\{(\mathcal{S}_c,\mathcal{M}^{\mathrm{ref}}_c)\}$;
group size $K$;
learning rate $\eta$;
stabilization constant $\zeta>0$

\State $\theta \gets \theta_{\mathrm{ref}}$

\For{each online round}

    \State
    $\theta_{\mathrm{old}} \gets \theta,
    \quad
    \mathcal{D} \gets \varnothing$

    \For{each sampled condition $c\sim\mathcal{C}$}
    \Comment{Topology-guided sample collection}

        \State Retrieve cached
        $(\mathcal{S},\mathcal{M}^{\mathrm{ref}})
        \gets
        (\mathcal{S}_c,\mathcal{M}^{\mathrm{ref}}_c)$

        \State
        $N \gets |\mathcal{S}|$

        \State Sample
        $x_0^{(i)}
        \sim
        p_{\theta_{\mathrm{old}}}
        (\cdot\mid c,\mathcal{S})$,
        $\quad i=1,\ldots,K$

        \State
        $\mathcal{M}^{(i)}
        \gets
        \mathrm{Dec}(x_0^{(i)}),
        \quad i=1,\ldots,K$

        \State Compute
        $D^{(i)}
        \gets
        D(x_0^{(i)})$,
        $\quad i=1,\ldots,K$,
        using Eq.~\ref{eq:regularized_topology_cost}

        \State
        $\bar D
        \gets
        K^{-1}\sum_{i=1}^{K}D^{(i)},
        \quad
        \sigma_D
        \gets
        \sqrt{
        K^{-1}
        \sum_{i=1}^{K}
        (D^{(i)}-\bar D)^2
        }$

        \State Compute token cost contributions
        $\{q_j^{(i)}\}_{j=1}^{N}$,
        $\quad i=1,\ldots,K$,
        using Eq.~\ref{eq:token_cost_contribution}

        \State
        $\bar q_j
        \gets
        K^{-1}
        \sum_{i=1}^{K}q_j^{(i)},
        \quad
        j=1,\ldots,N$

        \State
        $a_j^{(i)}
        \gets
        \dfrac{
        \bar q_j-q_j^{(i)}
        }{
        \sigma_D+\zeta
        },
        \quad
        i=1,\ldots,K,\;
        j=1,\ldots,N$
        \Comment{Global-advantage-preserving attribution}

        \State
        $\mathbf{a}^{(i)}
        \gets
        \{a_j^{(i)}\}_{j=1}^{N},
        \quad i=1,\ldots,K$

        \State
        $\mathcal{D}
        \gets
        \mathcal{D}
        \cup
        \left\{
        \left(
        c,\mathcal{S},x_0^{(i)},\mathbf{a}^{(i)}
        \right)
        \right\}_{i=1}^{K}$

    \EndFor

    \State Partition $\mathcal{D}$ into mini-batches
    $\{\mathcal{B}_m\}_{m=1}^{M}$

    \For{$m=1,\ldots,M$}
    \Comment{Anchored dual-branch flow optimization}

        \State Let
        $\mathcal{B}_m
        =
        \left\{
        \left(
        c^{(b)},
        \mathcal{S}^{(b)},
        x_0^{(b)},
        \mathbf{a}^{(b)}
        \right)
        \right\}_{b=1}^{|\mathcal{B}_m|}$

        \For{$b=1,\ldots,|\mathcal{B}_m|$}

            \State
            $N^{(b)}
            \gets
            |\mathcal{S}^{(b)}|,
            \quad
            \mathbf{a}^{(b)}
            =
            \{a_j^{(b)}\}_{j=1}^{N^{(b)}}$

            \State Sample
            $z^{(b)}
            \sim
            \mathcal{N}(0,1)$,
            $\quad
            t^{(b)}
            \gets
            \operatorname{sigmoid}(1+z^{(b)})$,
            $\quad
            \epsilon^{(b)}
            \sim
            \mathcal{N}(0,I)$

            \State
            $x_t^{(b)}
            \gets
            (1-t^{(b)})x_0^{(b)}
            +
            t^{(b)}\epsilon^{(b)}$

            \State
            $v^{\star,(b)}
            \gets
            \epsilon^{(b)}
            -
            x_0^{(b)}$

            \State
            $v_{\theta}^{(b)}
            \gets
            v_{\theta}
            \left(
            x_t^{(b)},
            t^{(b)},
            c^{(b)},
            \mathcal{S}^{(b)}
            \right)$

            \State
            $v_{\mathrm{old}}^{(b)}
            \gets
            \operatorname{sg}\!\left[
            v_{\theta_{\mathrm{old}}}
            \left(
            x_t^{(b)},
            t^{(b)},
            c^{(b)},
            \mathcal{S}^{(b)}
            \right)
            \right]$

            \For{$j=1,\ldots,N^{(b)}$}

                \If{$a_j^{(b)}\geq0$}

                    \State
                    $\ell_j^{(b)}
                    \gets
                    a_j^{(b)}
                    \left\|
                    v_{\theta,j}^{(b)}
                    -
                    v_j^{\star,(b)}
                    \right\|_2^2$

                \Else

                    \State
                    $v_{\mathrm{neg},j}^{(b)}
                    \gets
                    v_{\mathrm{old},j}^{(b)}
                    +
                    a_j^{(b)}
                    \left(
                    v_j^{\star,(b)}
                    -
                    v_{\mathrm{old},j}^{(b)}
                    \right)$

                    \State
                    $\ell_j^{(b)}
                    \gets
                    \left\|
                    v_{\theta,j}^{(b)}
                    -
                    v_{\mathrm{neg},j}^{(b)}
                    \right\|_2^2$

                \EndIf

            \EndFor

            \State
            $\ell^{(b)}
            \gets
            \sum_{j=1}^{N^{(b)}}
            \ell_j^{(b)}$

        \EndFor

        \State
        $\mathcal{L}_{\mathcal{B}_m}
        \gets
        \dfrac{1}{|\mathcal{B}_m|}
        \sum_{b=1}^{|\mathcal{B}_m|}
        \ell^{(b)}$

        \State
        $\theta
        \gets
        \theta
        -
        \eta
        \nabla_{\theta}
        \mathcal{L}_{\mathcal{B}_m}$

    \EndFor

\EndFor

\Statex \textbf{Output:} Fine-tuned Stage-2 flow model $\theta$

\end{algorithmic}
\end{algorithm}

\section{Limitations}

TopoFT substantially reduces non-manifold edges, non-manifold vertices, and boundary edges when regular surface topology is desired, but does not guarantee fully manifold or watertight outputs.
On complex shapes, local improvements can be subtle and some defects remain (Figs.~\ref{fig:qualitative_appearance3} and~\ref{fig:qualitative_appearance4}).

For applications requiring strict manifoldness or watertightness, TopoFT can be combined with downstream mesh repair, hole filling, or remeshing to enforce additional application-specific constraints.

\section{LATO.2 Experimental Details}
\label{app:topoft-lato2}
We describe the training and evaluation protocol for the LATO.2 experiment in Sec.~\ref{sec:lato2} (Table~\ref{tab:lato2}).

\paragraph{Training.}
We extract $64^3$ surface voxel grids and render matching images
for meshes from the Objaverse-XL training pool described in Sec.~\ref{sec:experimental_setup}.
Using the frozen V-Flow, V-VAE, and offset head, we cache a predicted
vertex set for each condition, targeting 2,000 vertices.

We distribute the edge-count regularizer using per-token edge counts as in Sec.~\ref{sec:token_credit}. The resulting token costs sum to the mesh-level cost. We compute the token attributions $a_j^{(i)}$ using Eq.~\ref{eq:advantage_decomposition}.

We apply the anchored dual-branch objective to T-Flow velocities and train for 400 steps with AdamW (batch size 8, learning rate $10^{-6}$). We select the checkpoint by validation performance.

\paragraph{Evaluation.}
We use the GSO test objects from Sec.~\ref{sec:experimental_setup}.
For each object, both models receive the same reference-derived
voxel grid and matching rendering, use the same cached predicted
vertices and initial noise, and generate one mesh each. This pairing isolates connectivity generation at fixed vertex positions. F-score@0.01 uses a threshold of 1\% of the reference bounding-box diagonal.

\end{document}